\documentclass[10pt,twocolumn,letterpaper]{article}

\usepackage[pagenumbers]{cvpr} %

\usepackage{adjustbox}   %
\usepackage{pifont}      %
\usepackage{placeins}    %
\usepackage{tabularx}
\usepackage{amssymb}
\usepackage{booktabs}
\usepackage{mathtools}

\definecolor{cvprblue}{rgb}{0.21,0.49,0.74}
\usepackage[pagebackref,breaklinks,colorlinks,allcolors=cvprblue]{hyperref}

\def\confName{CVPR}
\def\confYear{2027}

\newcommand{\ours}{LTA\xspace}
\newcommand{\SO}{\mathrm{SO}}
\graphicspath{{figures/}}

\title{Self-Supervised Camera-Controllable World Models \\ with Latent Transform Attention}

\author{
Youngjoon Jeong$^{1*}$ \quad
Hyunwoo Ryu$^{2*}$ \quad
Jinwoo Kim$^{3}$ \quad
Thomas W. Mitchel$^{4}$ \\
Floor Eijkelboom$^{5}$ \quad
Gihoon Kim$^{1}$ \quad
Takeru Miyato$^{6}$ \quad
Vincent Sitzmann$^{2\dagger}$ \quad
Taesup Kim$^{1\dagger}$ \\[0.5em]
{\normalsize $^{1}$Seoul National University \quad
$^{2}$Massachusetts Institute of Technology \quad
$^{3}$KAIST} \\
{\normalsize $^{4}$Reactor \quad
$^{5}$University of Amsterdam \quad
$^{6}$Elorian AI}
}
\begin{document}

\twocolumn[{%
  \maketitle
  \begin{center}
    \vspace{-1.5em}
    \captionsetup{type=figure}
    \includegraphics[width=0.97\linewidth]{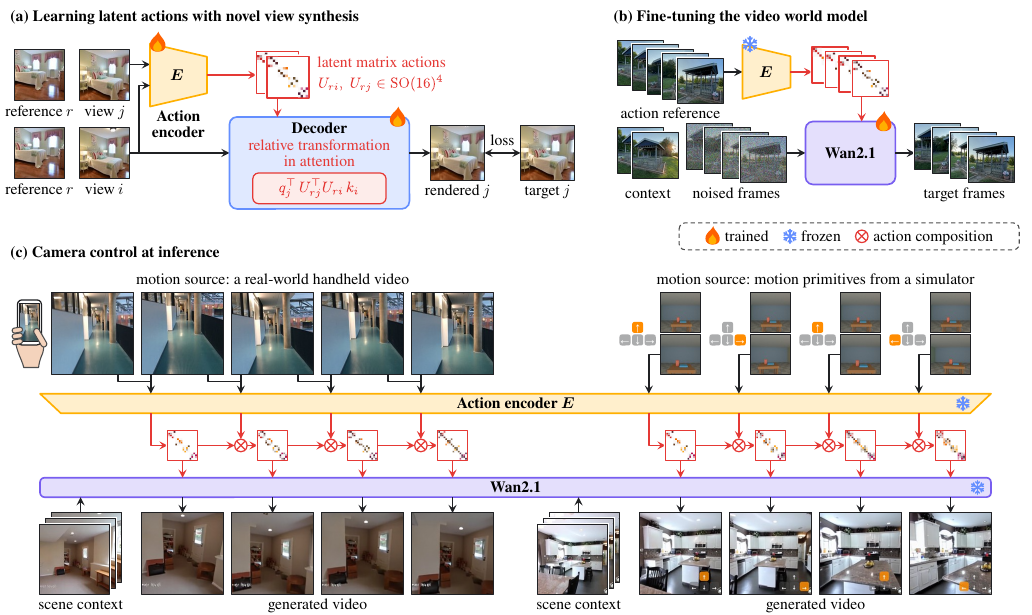}
    \captionof{figure}{\textbf{Overview.}
(a) An encoder maps a pair of views to a latent action, which is expressed as an orthogonal matrix. The encoder is trained through novel view synthesis, where the decoder uses these matrices as relative transformations in attention.
(b) With the encoder frozen, a video world model (Wan2.1) is fine-tuned to generate a video from context views and matrix-valued latent actions.
(c) At inference, the camera motion comes from any source video and the scene from the context views.}
    \label{fig:method_overview}
  \end{center}
}]

{\let\thefootnote\relax\footnotetext{$^{*}$Equal contribution. \quad $^{\dagger}$Equal advising.}}

\begin{abstract}
Latent actions learned from unlabeled video are a promising alternative to action labels for training controllable video world models.
However, a latent action only relates a pair of views, so a set of latent actions can be locally sound yet globally unsound: each is valid for its own pair of views, but together they may not correspond to any globally consistent whole.
Recent methods address this by regularizing latent actions to be compositional, but such regularization is often too strict and does not necessarily make the model exploit this structure.
We instead let compositionality emerge from the way the model uses latent actions.
To this end, we introduce Latent Transform Attention (\ours), which represents latent actions as orthogonal matrices and uses them inside attention as relative transformations between views.
In this way, reconstruction itself depends on compositions of latent actions, which encourages compositionality without explicit regularization.
We learn compositional, order-dependent actions through novel view synthesis with only a reconstruction loss and transfer them to a pretrained video diffusion model to train the camera-controllable video world model.
Across novel view synthesis and video world models, \ours controls camera motion more accurately than prior latent action models, with larger gains for more views and longer videos than seen in training.
It is also competitive with conditioning on estimated $SE(3)$ camera poses, suggesting that an explicit $SE(3)$ parameterization may not be required. 
Project page: \url{https://joon-stack.github.io/LTA/}.\par\vspace{-\baselineskip}

\end{abstract}

\section{Introduction}
\label{sec:intro}

Video world models are usually trained with an action label for every video, such as camera poses or movement commands~\cite{bar2025navigation,sun2025worldplay,zhao2026minwm}.
Latent action models remove this requirement by learning actions directly from unlabeled video~\cite{gao2025adaworld,jiang2026olaf,garrido2026learning}, but what makes a learned representation a good action remains poorly understood.
For instance, prior work has identified \emph{transferability} as one such property: a latent action should have the same effect regardless of the context in which it is applied~\cite{mitchel2026xfactor,jiang2026olaf}.
However, these methods do not consider \emph{compositionality}: their latent actions are unstructured vectors that carry no rule for how two actions combine.
Without it, the transitions that latent actions produce can be locally sound yet globally unsound: each is valid for its own pair of views, but together they may not correspond to any globally consistent whole.

Recent work on latent action models imposes compositionality by addition, with promising results~\cite{wei2026aclam,tang2026alam}.
However, even camera motion, the most basic action in a video world model, cannot be represented by addition, because it is non-commutative, that is, it depends on the order of actions.
While composition by matrix multiplication~\cite{li2026rotvla} addresses this problem, all these approaches share a limitation: they achieve compositionality through regularization.
This is often too strict an inductive bias, as not every transformation is composable.
It can also hinder optimization and limit representational capacity.
More fundamentally, regularizing representations does not necessarily encourage the model to exploit their compositional structure.
Consequently, it alone does not resolve the poor scaling to more views, where global consistency is harder to attain.

We instead let compositionality naturally emerge from the way the model uses latent actions, rather than enforcing it through regularization.
In a transformer, tokens from different views interact only through attention, which makes it a natural place for compositional structure.
Work on positional encoding has indeed shown that attention is an effective place to encode pairwise relations, from token positions~\cite{su2021roformer,yu2025comrope} to camera geometry~\cite{miyato2024gta,li2025prope}.
Notably, these encodings do not provide each of the $O(n^2)$ pairwise \emph{relative} relations separately, but assign each of the $n$ tokens an \emph{absolute} frame.
This is possible because token positions or camera poses are already globally consistent, and the mechanism is designed to respect this compositional structure.
For latent actions, however, a globally consistent structure is not given a priori, and has to be \emph{discovered} from local, pairwise observations.

We introduce Latent Transform Attention (\ours; \cref{fig:method_overview}), which brings this mechanism to latent actions, with a focus on representing camera motion for video world models.
\ours assigns each view an absolute latent frame, an orthogonal matrix whose composition is non-commutative, and uses these matrices inside attention to relate pairs of views.
These are learned from unlabeled video without pose supervision or 3D inductive bias, so their global consistency is not guaranteed.
Surprisingly, compositionality nevertheless emerges from reconstruction alone (see \cref{sec:supp-theory} in supplementary material for an analysis).
This mechanism is in line with the classical theory of human vision, which integrates successive observations by expressing them in a shared frame of reference~\cite{hinton1981role}.

We learn these latent actions through novel view synthesis (NVS) with only a reconstruction objective, and use them to control the camera of a pretrained video diffusion model.
Across NVS and video world models, \ours controls camera motion more accurately than prior self-supervised latent action models.
Moreover, the gap widens with more views and longer videos than seen in training, where global consistency matters most.
Remarkably, \ours also outperforms the same video model conditioned on $\mathrm{SE(3)}$ poses from a self-supervised estimator, and is comparable to one conditioned on poses from a supervised estimator, at the same training stage.
This suggests that accurate camera control does not require an explicit $\mathrm{SE(3)}$ parameterization: transferability and compositionality may suffice.

\noindent\textbf{Our contributions are as follows:}
\begin{itemize}
  \item We introduce Latent Transform Attention (\ours), which represents the latent action of each view as an orthogonal matrix and applies these matrices inside attention as relative transformations between views.
  \item We show that \ours learns compositional, order-dependent latent actions from unlabeled video with only a reconstruction loss, without regularizing for compositionality.
  \item \ours enables camera-controllable video world models without camera labels or 3D inductive biases. It outperforms prior self-supervised latent action models, with gains that grow up to $6\times$ more views and $3\times$ longer videos than seen in training, and is comparable to or outperforms conditioning on estimated $\mathrm{SE(3)}$ poses, suggesting that an explicit $\mathrm{SE(3)}$ parameterization may not be required.
\end{itemize}
\section{Related Work}
\label{sec:related}

\noindent\textbf{Latent Actions.}
Latent actions encode changes between two frames without action labels and can serve as pretrained representations for policies~\cite{schmidt2024learning,ye2025latent,bu2025univla,nvidia2025gr00tn1openfoundation,jeong2026polar} or world models~\cite{bruce2024genie,gao2025adaworld,jiang2026olaf,garrido2026learning}.
XFactor~\cite{mitchel2026xfactor} recovers latent actions representing camera poses through self-supervised NVS that transfer between scene contexts. 
Recent works~\cite{wei2026aclam,tang2026alam} learn additive composition for latent actions, while RotVLA~\cite{li2026rotvla} represents latent actions as matrices that can be chained via multiplication using an explicit composition objective.
We instead apply matrix actions as relative transformations inside attention, learning emergent composition through NVS without an explicit composition loss. %

\noindent\textbf{Relative Transforms in Attention.}
Rotary positional embeddings (RoPE)~\cite{su2021roformer,yu2025comrope,ostmeier2024liere} rotate queries and keys by position to encode relative positions in attention.
Alternatively, GTA~\cite{miyato2024gta} and PRoPE~\cite{li2025prope} encode camera geometry in attention through relative transformations derived from classical multi-view geometry~\cite{hartley2003multiple}.
In all of these methods, the encoded positions or camera poses are globally consistent by construction.
We apply the same mechanism to latent actions learned from unlabeled video, where no such structure is given and global consistency has to be discovered.

\noindent\textbf{Camera Control in Video Generation.}
Camera-controlled video models use explicit camera parameters~\cite{wang2024motionctrl,he2025cameractrl,ren2025gen3c,bai2025recammaster} or reference videos~\cite{luo2025camclonemaster} to specify the desired camera motion.
For interactive generation, world models condition rollouts on camera movements~\cite{bar2025navigation,sun2025worldplay}.
minWM~\cite{zhao2026minwm} provides a pipeline for converting pretrained video diffusion models into such camera-controllable autoregressive world models.
We build on this pipeline but replace the camera parameters with latent actions learned from unlabeled video, which act as relative transformations inside attention. During training, we infer latent actions from the same video which provides the reference and target frames. Thus, our approach requires neither camera parameters nor paired videos with matching camera trajectories for training.

\section{Method}
\label{sec:method}

\subsection{Latent Transform Attention}
\label{subsec:lta}
Given a reference view $i$ and a target view $j$, an encoder produces a latent action $z_{ij}$ that encodes the viewpoint change from $i$ to $j$.
We represent each latent action as a matrix $U_{ij}$ that belongs to a matrix group.
By construction, products and inverses remain in the group, and the identity matrix leaves features unchanged. The correspondence between these operations and viewpoint changes is learned through reconstruction.
Two viewpoint transformations generally do not commute, and if they are applied in a different order, they lead to different outcomes, which a sum of vectors cannot express because it is the same in any order.

We choose the special orthogonal group $\SO(n)$ as the matrix representation, because it provides some convenient properties.
The inverse of an orthogonal matrix is the transpose, so we do not need to calculate the inverse matrix to undo the transformation.
Also, they preserve feature norms even under repeated composition.
In contrast, the homogeneous $\mathrm{SE}(3)$ matrices used in GTA~\cite{miyato2024gta} can change feature norms through their translation components.
Our latent matrix actions need not explicitly represent physical camera poses, allowing us to use $\SO(n)$ transformations that preserve feature norms. 

We then map $z_{ij}$ to a block-diagonal matrix $U_{ij}=\bigoplus_{l=1}^{L}U^{(l)}(z_{ij})\in\mathbb{R}^{d\times d}$, where each block $U^{(l)}(z_{ij})\in\SO(n)$ and $d=Ln$ is the dimension of the attention head.
Following LieRE~\cite{ostmeier2024liere}, each block is parameterized through the exponential map of the Lie algebra $\mathfrak{so}(n)$.
\begin{equation*}
  U^{(l)}(z) = \exp\!\Big(\sum_{k=1}^{d_z} z_k\,\Omega^{(l)}_k\Big)
  \in \SO(n), \quad l=1,\dots,L,
\end{equation*}
where $z_k$ is the $k$-th entry of $z\in\mathbb{R}^{d_z}$, and $\{\Omega^{(l)}_k\}_{k=1}^{d_z}$ is a learned dictionary of $n\times n$ skew-symmetric matrices, i.e., elements of $\mathfrak{so}(n)$.
Since the exponential of a skew-symmetric matrix is a rotation, each $U^{(l)}(z)$ lies in $\SO(n)$ by construction.
In practice, we use $n=16$.

For multi-view inputs, we encode every view relative to a shared reference $r$, obtaining $U_{rj}$.
Following GTA~\cite{miyato2024gta}, we transform keys and values from view $j$ into the latent frame of query view $i$ using $U_{ri}^{\top}U_{rj}$:
\begin{equation}
  o_i = \sum_j \operatorname{softmax}_j\!\Big(
    \tfrac{1}{\sqrt d}\,q_i^\top U_{ri}^\top U_{rj}\,k_j
  \Big)\,U_{ri}^\top U_{rj}\,v_j ,
  \label{eq:attention}
\end{equation}
where $q_i$ and $k_j$ are queries and keys after patch-position RoPE~\cite{su2021roformer}, $v_j$ is the value, and $d$ is the head dimension.
Patch and head indices are omitted.
We implement this by transforming each view's queries, keys, and values by $U_{rj}$, applying standard attention, and transforming each output back by $U_{ri}^{\top}$, avoiding separate transformations for every view pair.

Matrix actions enter attention only through the pairwise products $U_{ri}^\top U_{rj}$, making Eq.~(\ref{eq:attention}) invariant to a common change of latent frame.
Specifically, left-multiplying all matrices by the same orthogonal matrix leaves these products unchanged.
This does not guarantee identical pairwise products when re-encoding with a different reference image, but consistency across such encodings can be learned through reconstruction training (\cref{tab:ablation}).
In \cref{sec:supp-theory} of the supplementary material, we analyze why this mechanism encourages global consistency without loss of generality.

\subsection{Learning Latent Actions through NVS}
\label{subsec:learninglatent}

We build our NVS training on XFactor~\cite{mitchel2026xfactor}, a self-supervised NVS method whose latent actions transfer across scenes.
We use its encoder architecture and train all parts from scratch, but change two things: the form of the action, from a vector to a matrix, and where it enters the model, from the decoder input to the attention.

The encoder pairs the reference $r$, the context view closest to the sampling window's temporal center, with each context or target view $j$ to produce $z_{rj}$, mapped to $U_{rj}$ as in \cref{subsec:lta}.
The encoder gives $z_{rr}=0$ by construction, so $U_{rr}=I$.
Following XFactor, the latent action has $d_z=256$ dimensions.

The decoder takes the patches of the context views and learnable query tokens in place of the target view.
Each decoder block has an attention within each view, an attention across views, and an MLP, and the attention across views is Eq.~\eqref{eq:attention}.
The attention heads of the decoder have $d=64$ channels, so each head has $L=4$ blocks, shared across heads and layers.

We split each image into two complementary halves like in XFactor~\cite{mitchel2026xfactor}: the encoder computes the action from one half and the decoder reconstructs the other with it, discouraging target appearance leakage through the action.
The latent action encoder, matrix mapping and decoder are jointly optimized with an L1 and LPIPS~\cite{zhang2018lpips} reconstruction loss.
Because the matrix actions enter attention only through the pairwise products in Eq.~\eqref{eq:attention}, training supervises the relation between every pair of views, not only each view's relation to the reference.
During reconstruction, this encourages the composed action $U_{ri}^\top U_{rj}$ to encode the transformation from $i$ to $j$, without an explicit composition loss.

\subsection{Camera-Controllable Video World Models}
\label{subsec:method-wm}
We use the latent action representation learned in Sec.~\ref{subsec:learninglatent} to control camera motion in a video world model. 
Since latent actions are inferred from images, the video model can be also trained on videos without camera labels.
We transfer the learned action encoder and matrix mapping to Wan2.1~\cite{wan2025}, keeping the encoder and mapping frozen.
Following WorldPlay~\cite{sun2025worldplay} and minWM~\cite{zhao2026minwm}, each self-attention block retains its original attention with 3D positional RoPE and gains a parallel branch using our matrix actions.
This branch applies the attention of Eq.~\eqref{eq:attention}, with video frames in place of views and without positional RoPE. 
The added branch's output projection is initialized to zero, preserving the pretrained model's output at initialization.
We repeat the learned four 16-channel blocks twice to match Wan's 128-channel attention heads.

Wan's VAE encoder has a temporal stride of four, so we extract latent actions every 4 frames to align them with the video latents.
Directly encoding the latent action between far frames with the encoder can be unreliable because they are likely to have little visual overlap.
We therefore shift the local reference every 8 frames and compose the resulting matrices along the chain, e.g., $U_{0,12}=U_{0,8}\,U_{8,12}$.
Accurate chaining relies on the learned consistency across reference images discussed in \cref{subsec:lta}, which we assess using composition accuracy in \cref{sec:ablations}.
This expresses each sampled frame relative to the last context frame while requiring direct encoding only between nearby frames.

\section{Experiments}
\label{sec:experiments}

\begin{table*}[t]
  \centering
  \caption{\textbf{NVS Results.} Pose probing, and pose transfer with five context views, averaged over four datasets.
  }
  \label{tab:nvs}
  \setlength{\tabcolsep}{3pt}
  \resizebox{\linewidth}{!}{\begin{tabular}{lrrrrrrrrrrrrrrrrrrr}
    \toprule
    & \multicolumn{9}{c}{Pose probing} & \multicolumn{10}{c}{Pose transfer} \\
    \cmidrule(lr){2-10}
    \cmidrule(lr){11-20}
    Model
    & \multicolumn{3}{c}{RRA $\uparrow$} & \multicolumn{3}{c}{RTA $\uparrow$} & \multicolumn{3}{c}{AUC $\uparrow$}
    & \multicolumn{3}{c}{RRA $\uparrow$} & \multicolumn{3}{c}{RTA $\uparrow$} & \multicolumn{3}{c}{AUC $\uparrow$}
    & FID $\downarrow$ \\
    \cmidrule(lr){2-4}
    \cmidrule(lr){5-7}
    \cmidrule(lr){8-10}
    \cmidrule(lr){11-13}
    \cmidrule(lr){14-16}
    \cmidrule(lr){17-19}
    & $10^\circ$ & $20^\circ$ & $30^\circ$ & $10^\circ$ & $20^\circ$ & $30^\circ$ & $10^\circ$ & $20^\circ$ & $30^\circ$
    & $10^\circ$ & $20^\circ$ & $30^\circ$ & $10^\circ$ & $20^\circ$ & $30^\circ$ & $10^\circ$ & $20^\circ$ & $30^\circ$ & \\
    \midrule
    XFactor~\cite{mitchel2026xfactor}
    & 92.09 & 97.15 & 98.25 & 76.60 & 89.11 & 92.92 & 44.85 & 64.16 & 73.04
    & 88.62 & 95.46 & 97.25 & 52.48 & 75.65 & 84.51 & 25.07 & 45.45 & 57.02 & \textbf{6.22} \\
    XFactor+Compose
    & 93.05 & 97.05 & 98.11 & 76.27 & 88.60 & 92.56 & 46.05 & 64.72 & 73.29
    & 87.79 & 94.98 & 96.95 & 50.38 & 74.94 & 84.04 & 22.74 & 43.62 & 55.60 & 6.80 \\
    \ours (Ours)
    & \textbf{94.78} & \textbf{98.00} & \textbf{98.67} & \textbf{81.15} & \textbf{90.77} & \textbf{93.90} & \textbf{52.93} & \textbf{69.86} & \textbf{77.34}
    & \textbf{89.19} & \textbf{95.69} & \textbf{97.38} & \textbf{54.06} & \textbf{77.08} & \textbf{85.79} & \textbf{25.90} & \textbf{46.68} & \textbf{58.29} & 6.75 \\
    \bottomrule
  \end{tabular}}
\end{table*}

\begin{table}[t]
\caption{\textbf{Camera Motion Transfer Results in Video World Models.} 192-frame generation from 13 context views, $3\times$ training horizon (64 frames), after DMD. Each score is the mean over three 64-frame windows. \ours achieves the highest RRA, RTA, and AUC and the lowest FVD.}
  \label{tab:video}
  \centering
  \footnotesize
  \setlength{\tabcolsep}{2.2pt}
  \adjustbox{max width=\linewidth}{%
    \begin{tabular}{lrrrrrrrrrr}
\toprule
Model & \multicolumn{3}{c}{RRA $\uparrow$} & \multicolumn{3}{c}{RTA $\uparrow$} & \multicolumn{3}{c}{AUC $\uparrow$} & FVD $\downarrow$ \\
\cmidrule(lr){2-4}\cmidrule(lr){5-7}\cmidrule(lr){8-10}
 & $10^\circ$ & $20^\circ$ & $30^\circ$
 & $10^\circ$ & $20^\circ$ & $30^\circ$
 & $10^\circ$ & $20^\circ$ & $30^\circ$ & \\
\midrule
XFactor~\citep{mitchel2026xfactor} & 50.25 & 71.32 & 80.43 & 35.82 & 61.56 & 73.07 & 9.71 & 25.65 & 37.28 & 822.89 \\
XFactor+Compose & 54.01 & 73.75 & 81.83 & 37.98 & 63.75 & 74.64 & 11.01 & 28.00 & 39.80 & 787.63 \\
AdaWorld~\citep{gao2025adaworld} & 23.44 & 44.33 & 58.25 & 6.90 & 19.10 & 31.84 & 0.64 & 3.24 & 7.22 & 1687.00 \\
Olaf-World~\citep{jiang2026olaf} & 25.77 & 48.09 & 62.55 & 10.08 & 27.54 & 42.94 & 1.08 & 5.26 & 11.17 & 1840.17 \\
\ours & \textbf{58.16} & \textbf{77.94} & \textbf{86.10} & \textbf{44.20} & \textbf{73.07} & \textbf{83.60} & \textbf{13.39} & \textbf{32.87} & \textbf{46.07} & \textbf{699.72} \\
\bottomrule
\end{tabular}
  }
\end{table}

\begin{table}[t]
\centering
\footnotesize
\setlength{\tabcolsep}{2.2pt}
\caption{\textbf{Comparison with SE(3) Camera Pose Conditioning.} RRA, RTA and AUC at $10^\circ$, $20^\circ$ and $30^\circ$ for 192-frame camera motion transfer from 13 context views after 4,000 AR steps, averaged over three 64-frame windows. 
Drop is the relative decrease of AUC at $30^\circ$ from frames 1--64 to frames 129--192.
}
\begin{adjustbox}{max width=\linewidth}
\begin{tabular}{lrrrrrrrrrr}
    \toprule
    Method
    & \multicolumn{3}{c}{RRA $\uparrow$}
    & \multicolumn{3}{c}{RTA $\uparrow$}
    & \multicolumn{3}{c}{AUC $\uparrow$}
    & Drop \\
    \cmidrule(lr){2-4}
    \cmidrule(lr){5-7}
    \cmidrule(lr){8-10}
    & $10^\circ$ & $20^\circ$ & $30^\circ$
    & $10^\circ$ & $20^\circ$ & $30^\circ$
    & $10^\circ$ & $20^\circ$ & $30^\circ$
    & (\%) $\downarrow$ \\
    \midrule
    VGGT-$\Omega$~\cite{wang2026vggtomega}
    & \textbf{45.5} & \textbf{61.9} & \textbf{70.9}
    & 24.8 & 44.2 & 56.3
    & \textbf{8.1} & \textbf{18.8} & 26.9 & 65.2 \\
    E-RayZer~\cite{zhao2026erayzer}
    & 39.9 & 57.1 & 67.3
    & 19.5 & 39.0 & 52.3
    & 5.6 & 14.6 & 22.2 & 67.8 \\
    \ours{} (Ours)
    & 42.7 & 60.9 & 70.3
    & \textbf{25.4} & \textbf{46.3} & \textbf{58.8}
    & 7.2 & 18.4 & \textbf{27.2} & \textbf{57.6} \\
    \bottomrule
\end{tabular}

\end{adjustbox}
\label{tab:camera}
\end{table}

\begin{figure}[t]
  \centering
  \includegraphics[width=\linewidth]{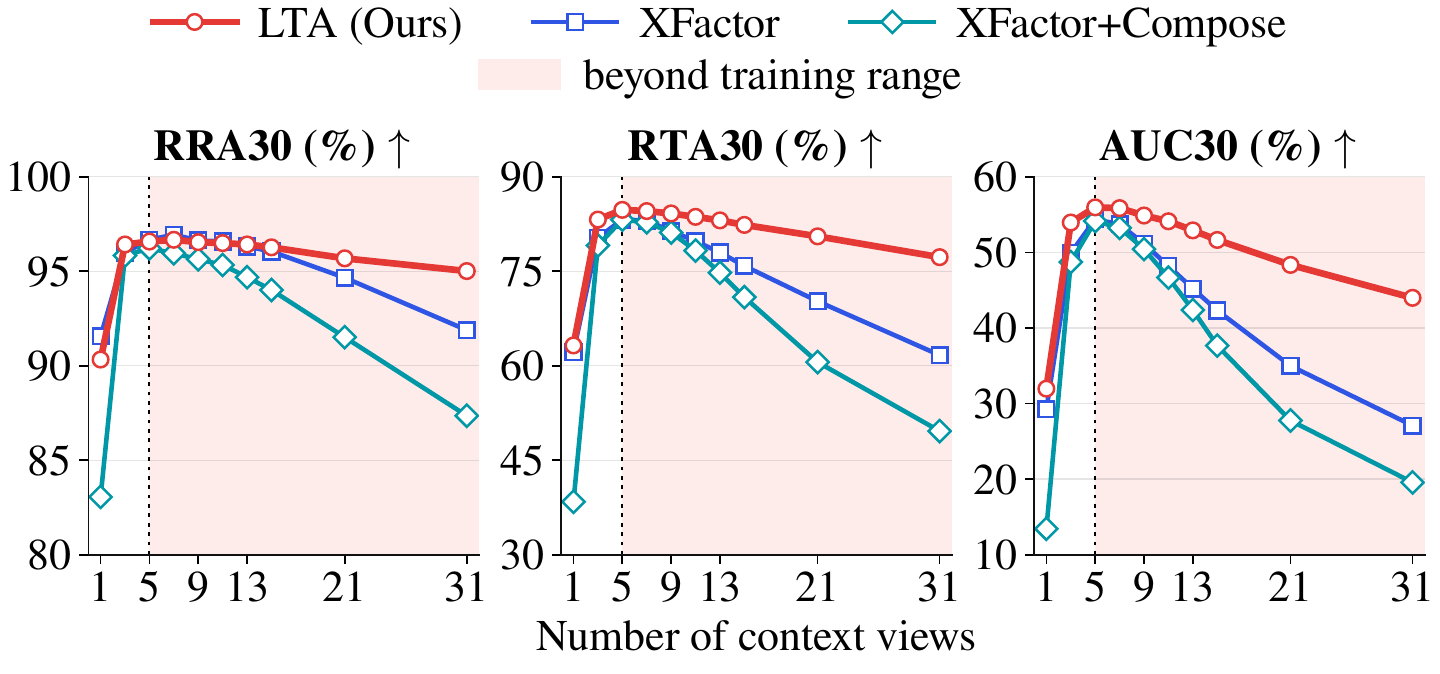}
  \caption{\textbf{NVS Pose Transfer with More Context Views.} RRA, RTA and AUC at $30^\circ$ with 1--31 context views, averaged over four datasets. The dashed line marks the five views used in training.
  }
  \label{fig:context}
\end{figure}

\begin{figure*}[t]
  \centering
  \includegraphics[width=\linewidth]{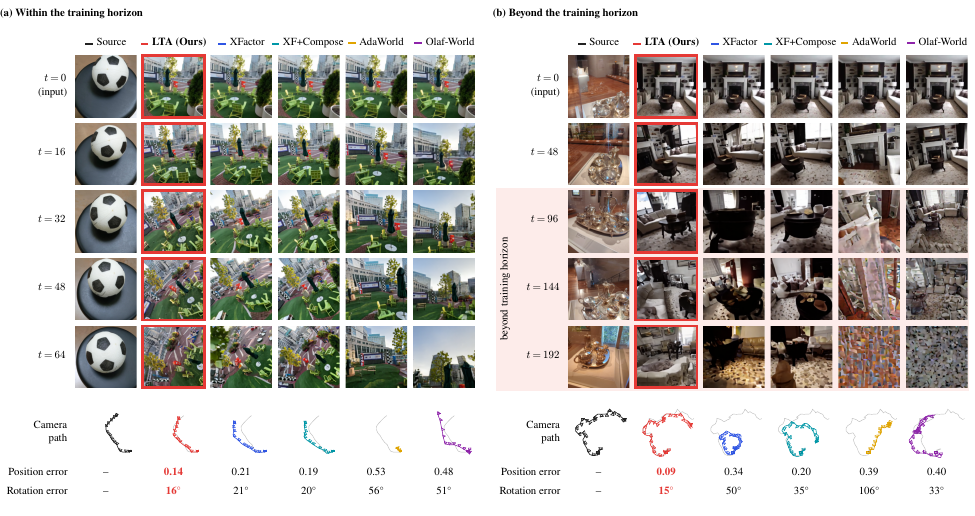}
  \caption{\textbf{Qualitative Examples of Camera Motion Transfer in Video World Models Within and Beyond the Training Horizon.} Each model starts from the same input context images ($t=0$) and follows the camera motion of the source video. (a) 64 frames, the training horizon. (b) 192 frames; shaded rows are beyond the training horizon. Bottom: estimated camera paths drawn over the source path (grey), with mean position and rotation errors.
Position errors are measured after scale alignment and normalized by the maximum displacement of the source camera.}
  \label{fig:qual_side_by_side}
\end{figure*}

\begin{figure}[t]
  \centering
  \includegraphics[width=\linewidth]{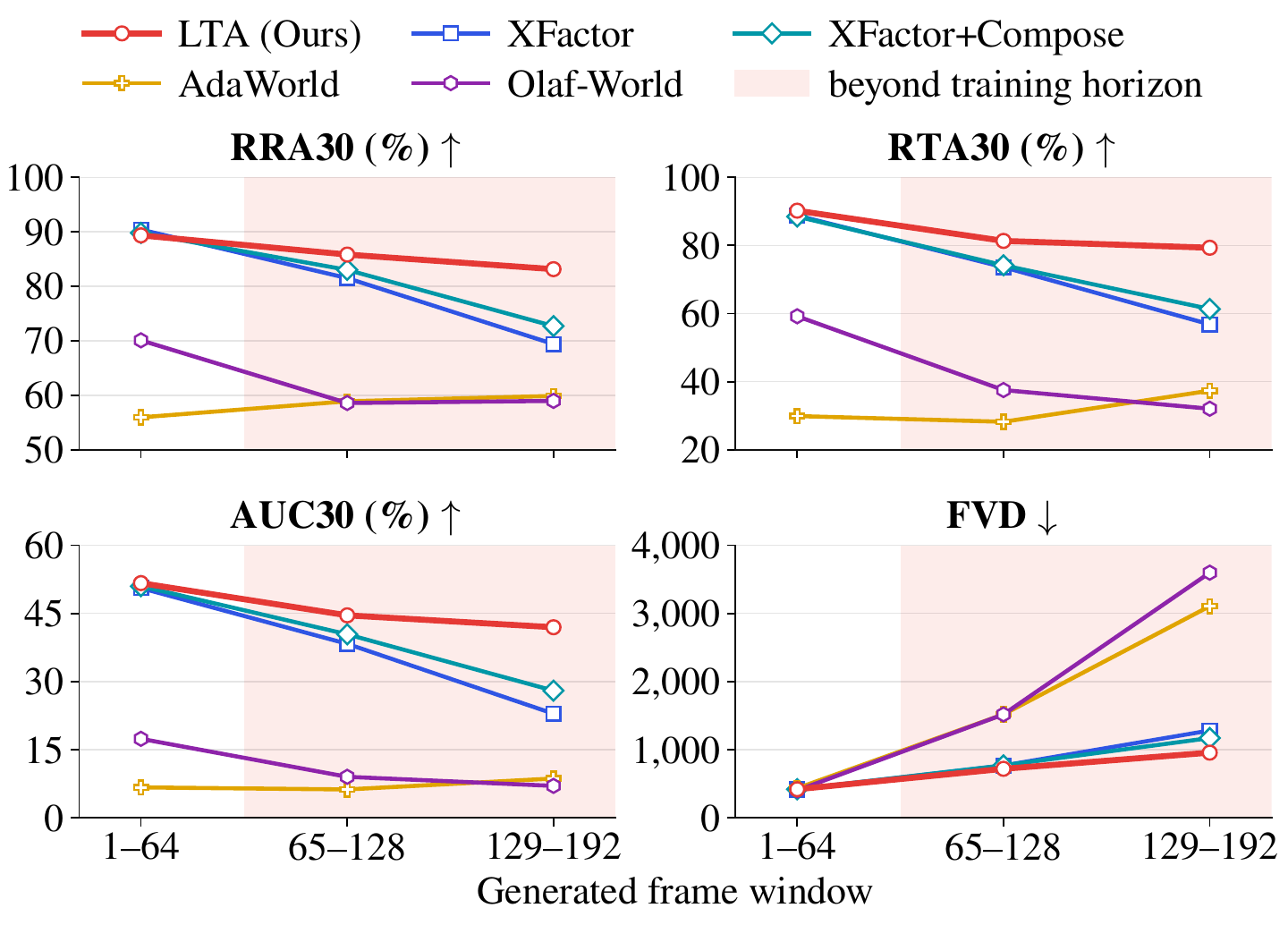}
 \caption{\textbf{Camera Motion Transfer in Video World Models beyond the Training Horizon.} RRA, RTA and AUC at $30^\circ$ and FVD for 192-frame generation from 13 context views after distribution matching distillation, in three 64-frame windows. All models are trained on 64 frames.}
  \label{fig:long-windows}
\end{figure}

We address research questions motivated by the design
choices in \cref{sec:method}.

\smallskip
\noindent\textbf{Q1.}
Does \ours control camera motion more accurately than prior self-supervised methods, in NVS and in video world models, within and beyond the training range?
(\cref{sec:nvs,sec:video})

\smallskip
\noindent\textbf{Q2.}
How does \ours compare with conditioning on estimated $\mathrm{SE}(3)$ camera poses under a matched training budget?
(\cref{sec:video})

\smallskip
\noindent\textbf{Q3.}
Does the gain come from learning composition, from the matrix representation, or from applying matrices as relative transformations inside attention?
(\cref{sec:ablations})

\smallskip
\noindent\textbf{Q4.}
Do the matrices behave as designed: does their composition follow the order of viewpoint changes, and do they help attention to find correct correspondences in different views?
(\cref{sec:non-commutativity,sec:crossview})

\subsection{Experimental Setup}
\begin{table*}[t]
\centering
\caption{\textbf{Ablations.} AUC at $30^\circ$ for NVS pose transfer with 5 and 31 context views (Fig.~\ref{fig:context}) and for frames 1--64 and 129--192 of 192-frame videos (Fig.~\ref{fig:long-windows}). Red numbers mean relative drop from the preceding column. Learning composition: trained with a composition loss or learned through attention without one (ours). Composition Hit@1 is how often the composed action is closest to the directly encoded action of the target frame among nine frames of the same scene. Without an explicit composition loss, \ours achieves Composition Hit@1 comparable to XFactor+Compose. Evaluation pairs for NVS context sweep differ from those used in Tab.~\ref{tab:nvs}.}
\label{tab:ablation}
\footnotesize
\setlength{\tabcolsep}{3.5pt}

\begin{tabular}{lcccclclc}
\toprule
& & & & \multicolumn{2}{c}{NVS context sweep} & \multicolumn{2}{c}{Video, 192 frames} & \\
\cmidrule(lr){5-6}\cmidrule(lr){7-8}
Model & \begin{tabular}{@{}c@{}}Action form\end{tabular} & Composition & \begin{tabular}{@{}c@{}}In attention\end{tabular} & 5 views & 31 views & 1--64 & 129--192 & \begin{tabular}{@{}c@{}}Composition Hit@1$\uparrow$\end{tabular} \\
\midrule
XFactor & vector &  &  & 54.4 & 27.1\,{\scriptsize\textcolor{red}{$\blacktriangledown$50.2\%}} & 50.6 & 22.9\,{\scriptsize\textcolor{red}{$\blacktriangledown$54.7\%}} & 38.0 \\
XFactor+Compose & vector & \checkmark &  & 54.1 & 19.6\,{\scriptsize\textcolor{red}{$\blacktriangledown$63.9\%}} & 51.0 & 28.0\,{\scriptsize\textcolor{red}{$\blacktriangledown$45.1\%}} & 70.1 \\
Projected Matrix & matrix & \checkmark &  & 55.1 & 21.2\,{\scriptsize\textcolor{red}{$\blacktriangledown$61.5\%}} & 31.2 & \xspace\xspace9.3\,{\scriptsize\textcolor{red}{$\blacktriangledown$70.3\%}} & 53.1 \\
\ours (Ours) & matrix & \checkmark & \checkmark & \textbf{56.0} & \textbf{44.0}\,{\scriptsize\textcolor{red}{$\blacktriangledown$21.4\%}} & \textbf{51.7} & \textbf{42.0}\,{\scriptsize\textcolor{red}{$\blacktriangledown$18.8\%}} & \textbf{70.6} \\
\bottomrule
\end{tabular}

\end{table*}
\label{sec:setup}

\noindent\textbf{Datasets.} We use RE10K~\cite{zhou2018re10k}, DL3DV~\cite{ling2024dl3dv}, MVImgNet~\cite{yu2023mvimgnet} and CO3Dv2~\cite{reizenstein2021co3d}, following XFactor~\cite{mitchel2026xfactor} for NVS training. For video world model training, we use the same datasets except for MVImgNet, whose sequences are too short for our video training windows.

\noindent\textbf{NVS Training and Baselines.}
We train NVS models first in the single-view stage and then in the multi-view stage, and report results after 200k multi-view steps.
We compare \ours with the following baselines: 
1) XFactor, representing viewpoint transformations as vectors and conditioning the decoder by mixing them with RGB features.
2) XFactor+Compose, augmenting XFactor with a composition loss that trains the decoder to predict target views using additively composed latent actions.
Inspired by the additive composition constraints of AC-LAM~\cite{wei2026aclam} and ALAM~\cite{tang2026alam}, this tests whether explicitly learning composition through a loss is enough to match \ours.

\noindent\textbf{Video World Model Training.}
All video world models start from Wan2.1-T2V-1.3B~\cite{wan2025} and follow the minWM recipe~\cite{zhao2026minwm}: bidirectional supervised fine-tuning (SFT) with flow matching, causal autoregressive (AR) training with teacher forcing, causal consistency distillation (CD)~\cite{zhao2026causalpp}, and distribution matching distillation (DMD)~\cite{yin2024dmd}.
The final generator uses four denoising steps per AR block.
SFT first uses one context image and then 13 context views, both with 64 target frames.
We report the main video results after 200 DMD steps and the comparisons in Tabs.~\ref{tab:camera} and~\ref{tab:structure} after 4,000 AR steps to avoid distilling every variant.
The relative rankings of models evaluated at both stages are largely consistent.
These results and the full training schedules are provided in the supplementary material.

\noindent\textbf{Video World Model Baselines.}
We compare against XFactor and XFactor+Compose, and additionally use  AdaWorld~\cite{gao2025adaworld} and Olaf-World~\cite{jiang2026olaf}, with their released checkpoints.
All vector baseline encoders are frozen during video model training, and their latent action vectors are accumulated by addition, the vector counterpart of the matrix product. 
A variant without accumulation is studied in \cref{tab:local-vs-accumulated}.
All baselines condition the video model using FiLM~\cite{perez2018film} after self-attention, which achieves the best motion transfer accuracy among the vector-conditioning schemes.
Other comparisons are shown in the supplementary material.

\noindent\textbf{Evaluation Protocols and Metrics.}
We train and evaluate NVS pose probes with GT camera poses and compare VGGT~\cite{wang2025vggt}-estimated relative poses of generated outputs with source GT poses in both NVS and video.
For NVS, we use five context views for pose transfer and 1--31 views for the context sweep.
For video, we generate 64 or 192 frames from 13 context views and evaluate camera motion transfer accuracy (which is basically same as pose transfer accuracy in NVS) in non-overlapping
64-frame windows.
We report relative rotation accuracy (RRA), relative translation accuracy (RTA), and AUC at $10^\circ$, $20^\circ$, and $30^\circ$ (\%; higher is better).
We also report FID~\cite{heusel2017gans} for NVS images and FVD~\cite{unterthiner2018fvd} for video clips (lower is better for both).
FID and FVD do not measure whether generated views follow the source camera motion, so even a model that fails at motion transfer can obtain favorable scores.
We therefore interpret these metrics jointly with pose accuracy.
Further evaluation details are provided in the supplementary material.

\subsection{Novel View Synthesis}
\label{sec:nvs}

\noindent\textbf{Evaluation under Training Conditions.}
\ours achieves the highest RRA, RTA and AUC in both pose probing and pose transfer when the five frames are given as context, achieving comparable generation quality (FID) (\cref{tab:nvs}).
Adding the composition loss does not show clear gains over XFactor.

\noindent\textbf{Generalization to More Context Views.}
We then vary the number of context views from 1 to 31 for the models trained with 5 context views, under a separate evaluation setup (\cref{fig:context}).
Beyond the training setting, \ours retains most of its accuracy, while the baselines lose much of theirs.
As in the evaluation under training conditions, adding composition loss is not helpful for this generalization.

\subsection{Camera-Controllable World Models}
\label{sec:video}

\noindent\textbf{Camera Motion Transfer.}
We generate 192 frames, three times the training horizon, using DL3DV source videos because sufficiently long sequences are mainly available in this dataset.
Averaged over three 64-frame windows, \ours achieves the highest RRA, RTA and AUC and the lowest FVD (\cref{tab:video}).
Beyond the training horizon, \ours keeps most of its transfer accuracy and its video quality (FVD) degrades the least, whereas XFactor, XFactor+Compose and Olaf-World lose much of both (\cref{fig:qual_side_by_side}b and \cref{fig:long-windows}).
AdaWorld shows low camera control accuracy across all windows.
Results for 64-frame generation within the training horizon are provided in the supplementary material.

\noindent\textbf{Comparison with SE(3) Camera Pose Conditioning.}
We also compare \ours with baselines that condition the video world models on camera parameters estimated by pretrained models.
We extract camera parameters using two different models:  1) VGGT-$\Omega$~\cite{wang2026vggtomega}, a large 3D foundation model trained with 3D supervision, and 2) E-RayZer~\cite{zhao2026erayzer}, trained through self-supervised 3D reconstruction.
The extraction models are frozen, and the predicted camera parameters are used to condition the Wan backbone through PRoPE~\cite{li2025prope}.
We use the same video training and evaluation protocols for all models and compare them on 192-frame generation after 4,000 AR steps (\cref{tab:camera}).
\ours performs comparably to VGGT-$\Omega$, and surpasses E-RayZer on every metric.
VGGT-$\Omega$ is more accurate in terms of rotational error, while \ours is superior in translational error and its AUC drops less over the 192 frames. One possible explanation for \ours{}'s higher translational accuracy is that orthogonal transformations encode positional displacement without changing feature norms, and this may help the downstream network avoid associating larger displacements with stronger gradients. 

\section{Analysis}
\label{sec:analysis}

\begin{table}[t]
\centering
\footnotesize
\setlength{\tabcolsep}{2pt}
\caption{\textbf{SO(2) vs.\ SO(16) Blocks.} RRA, RTA and AUC at $30^\circ$ for NVS pose probing and pose transfer, and for 64-frame video camera motion transfer from 13 context views after 4,000 AR steps.}
\label{tab:structure}
\begin{tabular}{lcccccccccc}
\toprule
& \multicolumn{3}{c}{Pose probe} & \multicolumn{4}{c}{Pose transfer} & \multicolumn{3}{c}{Video} \\
\cmidrule(lr){2-4}\cmidrule(lr){5-8}\cmidrule(lr){9-11}
Blocks & RRA & RTA & AUC & RRA & RTA & AUC & FID$\downarrow$ & RRA & RTA & AUC \\
\midrule
SO(2) & 97.9 & 90.2 & 67.8 & 95.9 & 81.2 & 51.2 & 7.73 & 87.9 & 74.7 & 39.7 \\
SO(16) & \textbf{98.7} & \textbf{93.9} & \textbf{77.3} & \textbf{97.4} & \textbf{85.8} & \textbf{58.3} & \textbf{6.75} & \textbf{89.4} & \textbf{78.5} & \textbf{45.2} \\
\bottomrule
\end{tabular}
\end{table}

\begin{figure}[t]
  \centering
  \includegraphics[width=\linewidth]{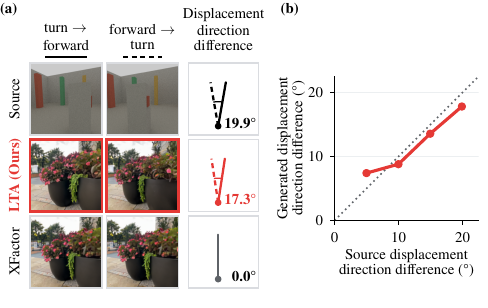}
\caption{\textbf{Effect of Composition Order.} (a) A $20^\circ$ turn and a forward move composed in the two orders. Final frames and displacement direction differences for the simulated source (top, rendered with Mitsuba~3~\cite{Mitsuba3}) and for the generations in a real scene (solid: turn $\to$ forward, dashed: forward $\to$ turn). XFactor composes by addition and yields the same video for both orders. (b) Mean displacement direction difference between the two orders for \ours, against that of the source, over 512 pairs per turn angle.}
  \label{fig:order}
\end{figure}

\subsection{Ablations}
\label{sec:ablations}
We examine how learning composition, representing actions as matrices, and exploiting composition in attention contribute to the gains of \ours (\cref{tab:ablation}).
We then test whether local action conditioning is sufficient to relate frames whose relationship is not given directly (\cref{tab:local-vs-accumulated}).

\noindent\textbf{Learning Composition.}
We first ask whether learning composition alone explains the gains of \ours.
Since error magnitudes are not directly comparable across vector and matrix action spaces with different geometries, we use a retrieval metric, Composition Hit@1.
This measures how often the composed action retrieves the directly encoded action of the target frame as its nearest neighbor among nine candidates from the same scene.
Without an explicit composition loss, \ours achieves composition accuracy comparable to XFactor+Compose, whose improved composition accuracy does not consistently translate into better transfer in NVS or video.
A similar trend holds for \ours: adding an explicit composition loss improves composition accuracy (Hit@1: $70.6\% \to 78.3\%$) but reduces downstream performance in our NVS pose transfer evaluation (RRA/RTA/AUC at $30^\circ$: $97.4/85.8/58.3 \to 96.8/83.5/54.5$, all in \%).
Higher composition accuracy alone therefore does not explain the gains of \ours.

\noindent\textbf{Matrix Representation.}
Next, we investigate whether representing and composing actions as matrices is sufficient to explain the gains of \ours.
We introduce Projected Matrix, which learns latent matrix actions with an explicit composition loss and composes them by matrix multiplication.
Each matrix block is multiplied with four learned vectors, and the results are flattened into a 256-dimensional vector.
This vector conditions the model as in XFactor, so the matrices do not transform queries, keys, or values.
This follows RotVLA~\cite{li2026rotvla} in using a linear matrix readout for conditioning.
Compared with XFactor+Compose, it improves NVS pose transfer but performs much worse in video camera control.
These results suggest that a matrix representation can improve NVS transfer, but is insufficient by itself to explain the gains of \ours.

\begin{table}[t]
\centering
\caption{\textbf{Local vs.\ Global Actions.} We conduct two separate evaluations on different sets of source--target pairs after DMD, both reporting AUC at $30^\circ$.
Left: 64-frame generation, measuring accuracy between frames farther apart in time.
Right: 192-frame generation, measuring accuracy within each of three successive 64-frame windows.
Red numbers show the relative drop from the first to the last column in each evaluation.}
\label{tab:local-vs-accumulated}
\setlength{\tabcolsep}{2.2pt}
\resizebox{\linewidth}{!}{\begin{tabular}{lcccccc}
\toprule
 & \multicolumn{3}{c}{Frames apart (64 frames)} & \multicolumn{3}{c}{Frame window (192 frames)} \\
\cmidrule(lr){2-4}\cmidrule(lr){5-7}
Conditioning & $\le$20 & 21--40 & 41--60 & 1--64 & 65--128 & 129--192 \\
\midrule
XFactor (global) & 49.4 & 46.1 & 38.6\,{\scriptsize\textcolor{red}{$\blacktriangledown$22.0\%}} & 50.6 & 38.3 & 22.9\,{\scriptsize\textcolor{red}{$\blacktriangledown$54.7\%}} \\
XFactor (local) & 30.1 & 20.7 & 13.3\,{\scriptsize\textcolor{red}{$\blacktriangledown$55.8\%}} & 37.1 & 34.8 & 33.6\,{\scriptsize\textcolor{red}{$\blacktriangledown$9.4\%}} \\
\ours & \textbf{53.8} & \textbf{49.5} & \textbf{41.5}\,{\scriptsize\textcolor{red}{$\blacktriangledown$22.8\%}} & \textbf{51.7} & \textbf{44.6} & \textbf{42.0}\,{\scriptsize\textcolor{red}{$\blacktriangledown$18.8\%}} \\
\bottomrule
\end{tabular}
}
\end{table}

\noindent\textbf{Exploiting Composition in Attention.}
Finally, we compare \ours with Projected Matrix to examine the use of matrix actions inside attention.
In \ours, the matrices transform query, key, and value features, so that relative transformations directly affect attention scores and feature aggregation.
\ours achieves higher transfer accuracy in both NVS and video, with smaller drops as the number of context views or the generation horizon increases.
Taken together, these ablations suggest that matrix representations can improve NVS transfer, while using their compositions to relate views inside attention is important for generalization beyond the training range.

\noindent\textbf{Local vs.\ Global Actions.}
World models based on latent actions~\cite{bruce2024genie,gao2025adaworld,jiang2026olaf} condition generation on local actions representing transitions between consecutive frames.
Our vector baselines instead condition each frame on accumulated (global) actions.
To test whether local action conditioning is sufficient to relate multiple frames, we train a local variant of XFactor that conditions each frame only on the action from its preceding anchor frame (Tab.~\ref{tab:local-vs-accumulated}).
The local variant stays relatively stable over longer videos, suggesting that the drop with accumulation may result from sums growing beyond the training range.
However, it is less accurate within the training horizon, and its accuracy falls as two frames get farther apart.
This suggests that with only local pairwise relations and no shared reference, the model struggles more to relate frames as they get farther apart in time.
\ours also accumulates actions to express each frame relative to a fixed shared reference, but attention receives only the relative transformation between two frames.
This offers the best of both worlds: accurate control across distant frames and robustness over long rollouts.

\noindent\textbf{Commutative SO(2) Blocks.}
We evaluate SO(2) blocks as a commutative alternative to SO(16), with identical action and attention head dimensions of 256 and 64.
The two variants use 32 and 4 blocks per head, with 32,768 and 262,144 mapping parameters, respectively.
SO(16) achieves higher accuracy in both NVS and camera motion transfer in video world models (\cref{tab:structure}).
Although block size also changes representational capacity, these results suggest that non-commutative transformations may be beneficial.

\begin{figure}[t]
  \centering
  \includegraphics[width=0.95\linewidth]{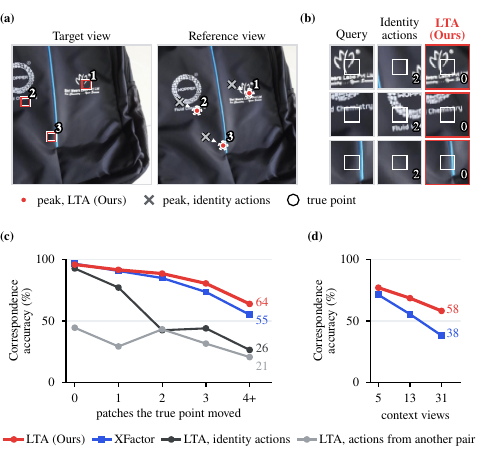}
  \caption{\textbf{Cross-View Attention Correspondence.} Attention of the fifth NVS decoder layer, averaged over heads, on CO3Dv2. (a) Three target patches and the reference patches with the highest attention; circles mark the true correspondences. (b) Close-ups, with the error in patches. (c) Correspondence accuracy by how far the true point moved between the two views. (d) Accuracy with 5, 13 and 31 context views.}
  \label{fig:attention}
\end{figure}

\subsection{Non-Commutative Composition}
\label{sec:non-commutativity}
We investigate whether the non-commutative composition of the learned latent actions reflects differences in camera displacement direction in generated videos.
To do this, we extract latent actions corresponding to ``turn'' and ``move forward'', and compose them in the two orders ``turn after move'' and ``move after turn''.
We generate a single AR block for each order using the same generation noise.
Using VGGT-estimated poses, we measure the displacement of the camera center from the initial frame to the end of the block and compare the angle between the two displacement vectors with the corresponding source GT angle.

For \ours, the mean angular differences follow the source GT angular differences (\cref{fig:order}).
These results show that non-commutative composition can reflect the magnitude of the displacement direction difference caused by reversing the order of camera motions.

\subsection{Cross-View Attention Analysis}
\label{sec:crossview}
We examine whether \ours helps cross-view attention find correct correspondences (\cref{fig:attention}).
On CO3Dv2, we measure patch correspondence accuracy using attention averaged over all heads from the fifth NVS decoder layer, where both models show the best accuracy.
We obtain GT correspondences by projecting point clouds into both views using the provided camera annotations.
A target patch is correctly matched if the reference patch with the highest attention weight lies within one patch of the GT correspondence.

With everything else fixed, replacing the matrix actions used to compute attention with identity matrices or matrices from other image pairs in other video clips reduces correspondence accuracy, especially for larger patch displacements between views.
This shows that correspondences are identified by transforming queries and keys with the learned matrices, not solely from pose information already present in the features.
We also compare \ours with XFactor while varying the patch displacement and the number of context views (5, 13, and 31), keeping the reference and target views fixed.
The gap in favor of \ours widens with larger patch displacements and with more context views than the five used in training.
With 31 context views, \ours achieves 58\% correspondence accuracy compared with 38\% for XFactor, consistent with its smaller drop in NVS pose transfer (\cref{fig:context}).

\section{Conclusion}
\label{sec:conclusion}
We presented \ours, which encourages compositionality by using compositions of latent matrix actions as relative transformations inside attention.
These actions are learned through NVS reconstruction alone, without camera labels or an explicit composition loss, and transferred unchanged to a pretrained video diffusion model.
In NVS and video world models, \ours controls camera motion more accurately than other latent action methods, with larger gains for more context views and longer videos than seen in training.
These results suggest that accurate camera control can be achieved without an explicit $\mathrm{SE(3)}$ parameterization, using transferable and compositional latent actions as relative transformations within attention.

\noindent\textbf{Limitations.}
While we attain better generalization than existing methods, we leave preserving visual quality and control across very long videos outside the training range as future work. In addition, we leave extension to general actions (e.g., manipulation) as future direction.

\section*{LLM Usage Statement}
We used ChatGPT (OpenAI) and Claude (Anthropic) for both writing and research. Writing: the tools polished text throughout the paper, including the related work section, checked citations, and helped refine how the authors' research ideas and claims are presented. Research: the tools wrote and modified code for model implementation, training, evaluation, and data preparation, helped run and monitor experiments, and wrote the scripts that produce the tables and figures; the authors reviewed and edited this code and its outputs. Every number and qualitative result reported in the paper is the output of an experiment executed with this code; none was written by an LLM. We also gave the manuscript to tools to obtain reviewer-style feedback. The authors take full responsibility for all content of this paper.

{
    \small
    \bibliographystyle{ieeenat_fullname}
    \bibliography{references}
}

\clearpage
\maketitlesupplementary

\section{Theory and Intuition}
\label{sec:supp-theory}

Here, we explain the theory and intuition underlying \ours, including the issues of enforcing compositionality of latent actions with regularization, an explanation of why using latent actions inside attention encourages compositionality, and a discussion on the choice of the matrix group.

\subsection{Issues of Enforcing Compositionality}
\label{sec:supp-strict}

As seen in the comparison with XFactor+Compose (\cref{sec:experiments}) and in our ablation studies (\cref{sec:ablations}), explicitly enforcing compositionality of latent actions through loss-based regularization leads to worse pose transfer accuracy than LTA in NVS.
We present an explanation for this phenomenon.

In general, a latent action is learned to encode as much (transferable) information as possible about the changes between two frames.
While our NVS dataset for learning latent actions mostly consists of viewpoint changes driven by camera motions (\cref{sec:setup}), it also contains other subtle transformations, such as exposure changes, lighting shifts, and motion blur.
As such, in a purely data-driven setting, it is natural that a well-learned latent action would capture all of those transformations in a transferable way, although camera motion would be dominant as per the data distribution, allowing us to use the latent actions for camera control.

The presence of such ``noisy'' transformations in the data poses a challenge for methods that strictly enforce compositionality, as some of those are not composable or invertible.
For instance, transformations that discard information cannot be undone, and actions estimated from only two views are often uncertain, so they rarely compose perfectly.
Requiring exact compositionality $U_{ij}U_{jk}=U_{ik}$ and invertibility $U_{ji}=U_{ij}^{-1}$ of every latent action is therefore an inductive bias misaligned with real data, and imposing it can hurt learning and generalization.
\ours resolves this issue by leaving latent actions unconstrained and letting the model discover compositional action components from the data through the reconstruction objective of NVS (\cref{subsec:learninglatent}), thereby embodying a small instance of the bitter lesson~\cite{sutton2019bitter}.

\subsection{Compositionality Can Emerge from Attention}
\label{sec:supp-emerge}

Having shown that enforcing compositionality can hurt pose transfer, we now present an explanation of how LTA can discover compositional actions although not enforced to do so.
The idea is that under LTA's attention structure, any failure of compositionality appears as an inconsistency across choices of reference view that the decoder must resolve across views and scenes, so reconstruction naturally pushes latent actions toward global consistency.

Let $U_{ri}$ be the latent action matrix assigned to a view $i$ with reference view $r$, and $U_{rr}=I$.
In \ours, these matrices appear only in the products $U_{ri}^\top U_{rj}$ between views $i$ and $j$ (\cref{eq:attention}).
Let $\Phi(U_{r1},\dots,U_{rn})$ denote the decoder's output at the target view given the matrices encoded relative to reference $r$ (\cref{subsec:learninglatent}).
We omit the fixed context images from the notation. Under the transferability objective, a latent action extracted from one scene is trained to have the same effect in another~\cite{mitchel2026xfactor}, so we assume as a working simplification that how the decoder interprets a set of matrices does not depend on the specific scene content.

For any orthogonal matrix $H$, which transforms the reference frame $r$ to another viewpoint, it holds that
\begin{equation}
  \Phi(HU_{r1},\dots,HU_{rn})=\Phi(U_{r1},\dots,U_{rn}),
  \label{eq:supp-left}
\end{equation}
because $(HU_{ri})^\top(HU_{rj})=U_{ri}^\top U_{rj}$.
This invariance holds across the entire decoder $\Phi$, not just the attention weights. As each attention output is mapped back to its own view's frame, $H$ cancels out before any subsequent per-token layer is applied.
This is the core architectural symmetry of \ours.

Consider two context views $a, b$ and a target view $t$.
With $a$ as the reference, the output is $\Phi(I, U_{ab}, U_{at})$.
With $b$ as the reference and applying \cref{eq:supp-left} with $H = U_{ba}^\top$, we have
\begin{align}\Phi(U_{ba}, I, U_{bt})
&= \Phi(I, U_{ba}^\top, U_{ba}^\top U_{bt})
= \Phi(I, U_{ab} Z_b, U_{at} Z_t),\nonumber\\
Z_b &\coloneqq U_{ab}^\top U_{ba}^\top = (U_{ba} U_{ab})^\top,\label{eq:inverse-consistency}\\
Z_t &\coloneqq U_{at}^\top U_{ba}^\top U_{bt} = (U_{ba}U_{at})^\top U_{bt},\label{eq:holonomy}
\end{align}
where $Z_b$ measures the failure of inverse consistency between $a$ and $b$,
and $Z_t$ is the compositionality (cocycle) mismatch, i.e., the holonomy, accumulated around the closed loop $b\to a\to t\to b$.

Now, because the true target image at the view $t$ does not depend on whether we chose $a$ or $b$ as the reference, an ideal decoder must satisfy:
\begin{equation*}
\Phi(I, U_{ab}, U_{at}) \approx \Phi(I, U_{ab} Z_b, U_{at} Z_t).
\end{equation*}
This generalizes directly to multiple context views (i.e., the multi-view setting).
With context views $1, \dots, n$, applying Eq.~\eqref{eq:supp-left} with $H = U_{ba}^\top$ gives every view $i$ its own factor,
\begin{equation}
\Phi\bigl(\{U_{ai}\}_i\bigr) \approx \Phi\bigl(\{U_{ai} Z_{iab}\}_i\bigr),
\quad Z_{iab} = U_{ai}^\top U_{ba}^\top U_{bi}.
\label{eq:supp-consistency}
\end{equation}
We note that $Z_{iab}$ expresses both the inverse consistency mismatch and the holonomy, as $Z_{bab} = (U_{ba} U_{ab})^\top$ equals $Z_b$ in \cref{eq:inverse-consistency} and $Z_{tab}$ equals $Z_t$ in \cref{eq:holonomy}.

\cref{eq:supp-consistency} holds trivially if the latent actions are globally composition (cocycle) consistent, i.e., $Z_{iab} = I$ for all $i, a, b$ (which entails the inverse consistency $U_{ba} = U_{ab}^\top$). Such consistency, however, is practically unattainable, since each $U_{ij}$ is inferred by a two-view encoder from a single pair of views. Enforcing it explicitly, either with a composition consistency loss or by regularizing Eq.~\eqref{eq:supp-consistency} directly, is therefore too strong a constraint and can limit scalability. Instead, the remaining inconsistency $Z_{iab} \neq I$ has to be resolved by the multi-view decoder itself.

We now present the main point of the analysis.
\cref{eq:supp-consistency} does not \emph{require} $Z_{iab} = I$ as a necessity, but the closer each $Z_{iab}$ is to the identity, the less the decoder has to resolve. With more views, there are more triangles, and each adds its own inconsistency for the decoder to resolve. By transferability, the decoder has to do this in every scene. Therefore, we posit that minimizing the reconstruction loss of NVS would push latent actions toward small holonomy and inverse consistency, even without explicit regularization.
Indeed, the difference between the relative actions of the same view pair under two references decreases during training, which vanishes when every $Z_{iab} = I$ (\cref{fig:training-metrics}), and empirically $U_{ba}^\top$ retrieves $U_{ab}$ in 65.9\% of cases for LTA, about twice as often as for the 38.2\% of XFactor.

Lastly, as discussed in \cref{sec:supp-strict}, not every transformation in real data is composable or invertible.
Our latent actions can still represent such transformations, as the representation leaves the freedom $U_{ac}^\top (U_{ba}^\top U_{bc}) = Z_{cab} \neq I$.
A composition consistency loss, e.g., $\sum_{a,b,c}\lVert U_{ba}^\top U_{bc}-U_{ac}\rVert_F^2$, removes this freedom and thus enforces the encoder to discard them.
Our mechanism imposes no such constraint.
\cref{eq:supp-consistency} can hold even when $U_{ba}^\top U_{bc}\neq U_{ac}$, as long as the decoder resolves the inconsistency.
In \ours, compositionality is thus encouraged automatically to the extent supported by data.

\subsection{Remarks on the Matrix Group}

\noindent\textbf{Orthogonality Is Convenient, Not Required.}
In its general form, GTA~\cite{miyato2024gta} transforms keys and values by $U_{rj}$, queries by $U_{ri}^{-\top}$, and outputs by $U_{ri}^{-1}$, so the decoder depends on the matrices only through $U_{ri}^{-1}U_{rj}$.
The symmetry analysis in \cref{sec:supp-emerge} holds for more general matrix groups, with transposes replaced by inverses.
We use special orthogonal matrices because they are numerically simple.
The inverse is the transpose, so no matrix inversion or linear solve is needed.
They preserve norms, so transformed queries and keys keep their scale, which is compatible with query--key normalization, and repeated composition neither amplifies nor attenuates features.
For the same reason, the holonomy $Z_{iab}$ is a rotation, which changes the direction of a token but not its magnitude.

\noindent\textbf{Expressivity of a Compact Group.}
$\SO(n)$ is compact while $\mathrm{SE(3)}$ is not, so orthogonal matrices cannot represent $\mathrm{SE(3)}$ exactly.
In practice, however, this is not a limitation.
By the In\"on\"u--Wigner contraction, $\mathrm{SE(3)}$ is a limit of $\SO(4)$: rotations of a 3-sphere of radius $R$ approximate rigid motions of flat space on any region small compared to $R$, with an error that vanishes as $R$ grows.
Each $\SO(16)$ block contains $\SO(4)$ and is far more expressive, and the scenes we aim to represent are bounded in practice.
Standard RoPE~\cite{su2021roformer} similarly compactifies noncompact translations in $\mathbb{R}$ onto $U(1)\cong\SO(2)$.

Conversely, the non-compactness of $\mathrm{SE(3)}$ can be a liability.
Homogeneous $\mathrm{SE(3)}$ matrices change feature norms through their translation part~\cite{miyato2024gta}, and translation magnitudes are unbounded and depend on scene scale, so poses outside the range seen in training become more likely as autoregressive rollouts get longer.
Orthogonal matrices, in contrast, live in a compact set however many are composed.
This is consistent with \cref{tab:camera}: over long rollouts, \ours degrades less than conditioning on estimated $\mathrm{SE(3)}$ poses.

\section{Evaluation Details}
\label{sec:supp-eval}

\begin{table*}[t]
  \centering
  \footnotesize
  \setlength{\tabcolsep}{2pt}
  \begin{minipage}[b]{0.47\linewidth}
    \centering
    \caption{\textbf{NVS Pose Probing per Dataset.} RRA, RTA and AUC at $10^\circ$, $20^\circ$ and $30^\circ$ for pose probing on each dataset after 200k multi-view training steps. \ours achieves the highest RRA, RTA, and AUC on every dataset.}
    \label{tab:nvs-probe-datasets}
    \adjustbox{max width=\linewidth}{\begin{tabular}{lrrrrrrrrr}
\toprule
Model & \multicolumn{3}{c}{RRA $\uparrow$} & \multicolumn{3}{c}{RTA $\uparrow$} & \multicolumn{3}{c}{AUC $\uparrow$} \\
\cmidrule(lr){2-4}\cmidrule(lr){5-7}\cmidrule(lr){8-10}
 & $10^\circ$ & $20^\circ$ & $30^\circ$ & $10^\circ$ & $20^\circ$ & $30^\circ$ & $10^\circ$ & $20^\circ$ & $30^\circ$ \\
\midrule
\multicolumn{10}{l}{\textit{RE10K}} \\
XFactor~\citep{mitchel2026xfactor} & 97.94 & 99.27 & 99.55 & 76.23 & 90.43 & 94.56 & 47.31 & 66.40 & 75.21 \\
XFactor+Compose & 98.05 & 99.23 & 99.52 & 75.81 & 90.71 & 94.80 & 46.35 & 65.99 & 75.03 \\
\ours{} & \textbf{98.53} & \textbf{99.45} & \textbf{99.65} & \textbf{82.33} & \textbf{93.31} & \textbf{96.29} & \textbf{54.35} & \textbf{72.01} & \textbf{79.70} \\
\addlinespace
\multicolumn{10}{l}{\textit{DL3DV}} \\
XFactor~\citep{mitchel2026xfactor} & 94.31 & 97.97 & 98.87 & 79.76 & 92.45 & 95.67 & 48.94 & 68.06 & 76.70 \\
XFactor+Compose & 95.52 & 97.97 & 98.92 & 78.92 & 91.23 & 94.92 & 49.78 & 68.19 & 76.51 \\
\ours{} & \textbf{97.24} & \textbf{98.99} & \textbf{99.38} & \textbf{86.86} & \textbf{95.03} & \textbf{97.00} & \textbf{59.83} & \textbf{75.96} & \textbf{82.67} \\
\addlinespace
\multicolumn{10}{l}{\textit{MVImgNet}} \\
XFactor~\citep{mitchel2026xfactor} & 89.77 & 97.29 & 98.47 & 92.06 & 97.09 & 98.05 & 55.42 & 74.32 & 81.91 \\
XFactor+Compose & 91.94 & 97.35 & 98.46 & 91.96 & 97.11 & 98.01 & 58.34 & 76.04 & 83.04 \\
\ours{} & \textbf{94.63} & \textbf{98.30} & \textbf{98.88} & \textbf{95.17} & \textbf{97.97} & \textbf{98.58} & \textbf{66.51} & \textbf{81.24} & \textbf{86.81} \\
\addlinespace
\multicolumn{10}{l}{\textit{CO3Dv2}} \\
XFactor~\citep{mitchel2026xfactor} & 86.35 & 94.08 & 96.12 & 58.35 & 76.46 & 83.38 & 27.74 & 47.87 & 58.36 \\
XFactor+Compose & 86.69 & 93.67 & 95.56 & 58.41 & 75.33 & 82.52 & 29.72 & 48.65 & 58.59 \\
\ours{} & \textbf{88.74} & \textbf{95.27} & \textbf{96.77} & \textbf{60.25} & \textbf{76.75} & \textbf{83.73} & \textbf{31.02} & \textbf{50.23} & \textbf{60.18} \\
\bottomrule
\end{tabular}}
  \end{minipage}\hfill
  \begin{minipage}[b]{0.51\linewidth}
    \centering
    \caption{\textbf{NVS Pose Transfer per Dataset.} RRA, RTA and AUC at $10^\circ$, $20^\circ$ and $30^\circ$ and FID for pose transfer with five context views on each dataset after 200k multi-view training steps. \ours achieves the highest or near-highest RRA, RTA, and AUC with comparable FID on every dataset.}
    \label{tab:nvs-tps-datasets}
    \adjustbox{max width=\linewidth}{\begin{tabular}{lrrrrrrrrrr}
\toprule
Model & \multicolumn{3}{c}{RRA $\uparrow$} & \multicolumn{3}{c}{RTA $\uparrow$} & \multicolumn{3}{c}{AUC $\uparrow$} & FID $\downarrow$ \\
\cmidrule(lr){2-4}\cmidrule(lr){5-7}\cmidrule(lr){8-10}
 & $10^\circ$ & $20^\circ$ & $30^\circ$ & $10^\circ$ & $20^\circ$ & $30^\circ$ & $10^\circ$ & $20^\circ$ & $30^\circ$ & \\
\midrule
\multicolumn{11}{l}{\textit{RE10K}} \\
XFactor~\citep{mitchel2026xfactor} & 97.02 & 98.86 & 99.26 & 51.50 & 74.26 & 83.50 & 26.92 & 46.43 & 57.50 & \textbf{4.55} \\
XFactor+Compose & 96.83 & 98.59 & 99.11 & 48.69 & 73.05 & 82.85 & 24.40 & 44.21 & 55.75 & 4.84 \\
\ours{} & \textbf{97.49} & \textbf{99.03} & \textbf{99.39} & \textbf{54.72} & \textbf{77.63} & \textbf{86.36} & \textbf{28.41} & \textbf{48.88} & \textbf{60.18} & 4.91 \\
\addlinespace
\multicolumn{11}{l}{\textit{DL3DV}} \\
XFactor~\citep{mitchel2026xfactor} & 91.71 & 96.25 & 97.60 & 62.63 & 83.65 & 90.53 & 32.79 & 54.03 & 65.07 & \textbf{7.67} \\
XFactor+Compose & 91.48 & 95.79 & 97.20 & 59.58 & 82.64 & 89.95 & 29.49 & 51.63 & 63.21 & 9.23 \\
\ours{} & \textbf{92.24} & \textbf{96.51} & \textbf{97.64} & \textbf{64.37} & \textbf{84.79} & \textbf{91.36} & \textbf{33.81} & \textbf{55.36} & \textbf{66.28} & 8.81 \\
\addlinespace
\multicolumn{11}{l}{\textit{MVImgNet}} \\
XFactor~\citep{mitchel2026xfactor} & 82.19 & \textbf{93.69} & \textbf{96.51} & 61.97 & 86.25 & 92.83 & 26.57 & 50.69 & 63.40 & \textbf{5.90} \\
XFactor+Compose & 80.21 & 93.01 & 96.20 & 61.25 & \textbf{86.71} & 93.12 & 24.34 & 49.42 & 62.63 & 5.94 \\
\ours{} & \textbf{82.60} & 93.66 & 96.41 & \textbf{62.79} & 86.56 & \textbf{93.16} & \textbf{27.02} & \textbf{51.23} & \textbf{63.86} & 6.15 \\
\addlinespace
\multicolumn{11}{l}{\textit{CO3Dv2}} \\
XFactor~\citep{mitchel2026xfactor} & 83.56 & 93.05 & 95.62 & 33.82 & 58.44 & 71.16 & 13.98 & 30.68 & 42.11 & \textbf{6.78} \\
XFactor+Compose & 82.63 & 92.53 & 95.26 & 32.01 & 57.36 & 70.25 & 12.73 & 29.23 & 40.81 & 7.18 \\
\ours{} & \textbf{84.41} & \textbf{93.56} & \textbf{96.06} & \textbf{34.36} & \textbf{59.33} & \textbf{72.29} & \textbf{14.36} & \textbf{31.24} & \textbf{42.85} & 7.14 \\
\bottomrule
\end{tabular}}
  \end{minipage}
\end{table*}

\begin{figure*}[t]
  \centering
  \includegraphics[width=0.9\textwidth]{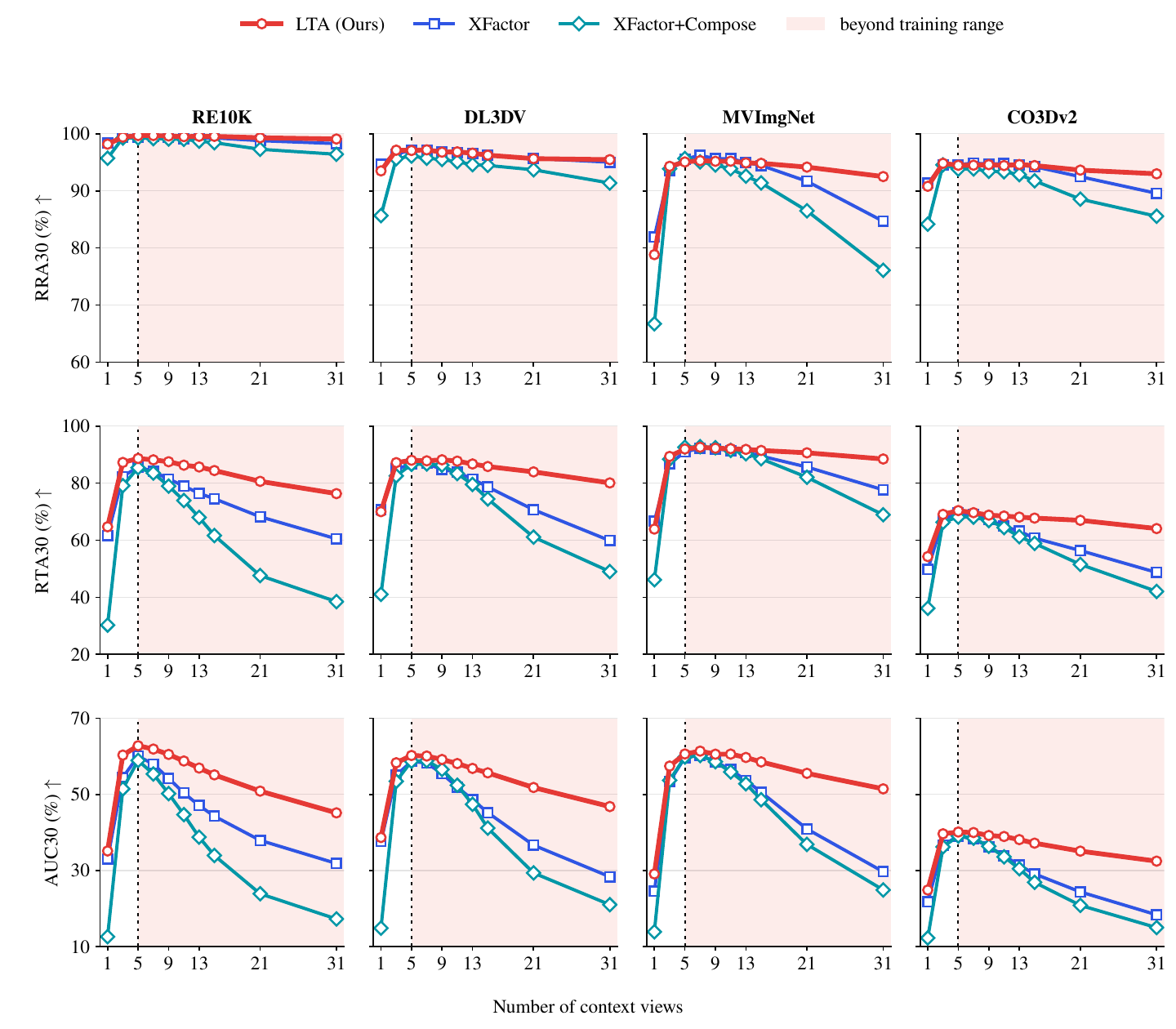}
  \caption{\textbf{NVS Pose Transfer with More Context Views per Dataset.} RRA, RTA and AUC at $30^\circ$ with 1--31 context views on each dataset. The dashed line marks the five views used in training. \ours shows a smaller accuracy drop than XFactor and XFactor+Compose on every dataset as context views increase beyond the training range.}
  \label{fig:context-datasets}
\end{figure*}

\noindent\textbf{Pose Metrics.}
We evaluate camera poses by comparing estimated poses with the corresponding GT poses over all pairs of views.
For pose probing, the estimates are the probe's predictions for the input views.
For pose transfer and camera motion transfer in video, the estimates are obtained by VGGT-1B~\cite{wang2025vggt} from the generated images, and the GT poses are those of the source frames at the same positions.
Following VGGT, we report RRA, RTA, and AUC.
For each pair of views, the rotation error is the angle between the estimated and GT relative rotations, and the translation error is the angle between the estimated and GT relative translation directions.
RRA and RTA at $\tau$ are the fractions of pairs whose rotation and translation errors, respectively, are below $\tau$ degrees.
AUC at $\tau$ is the area under the curve of the fraction of pairs whose larger error is below a threshold, for thresholds from 0 to $\tau$ degrees.

\noindent\textbf{NVS Pose Probing.}
We follow the pose probe of XFactor~\cite{mitchel2026xfactor}.
For each model and dataset, a three-layer MLP with feature dimension 256 predicts GT camera poses from the frozen latent actions $z$.
For \ours, $z$ is the latent action before the matrix mapping.
Each example has five views encoded relative to a shared reference view, and the probe maps each view's latent action to a translation and a rotation, which is projected onto $\mathrm{SO}(3)$ with SVD.
The loss compares the relative poses of all view pairs, using a squared error on rotation matrices and an L1 error on translations after fitting one scale per trajectory, so it depends on neither the world frame nor the translation scale.
We train each probe for 10,000 steps with AdamW (batch size 64, learning rate $10^{-4}$, no weight decay) on 20,000 training trajectories sampled within windows of at most 100, 12, 12, and 20 frames for RE10K, DL3DV, MVImgNet, and CO3Dv2, respectively.
We evaluate on 4,000 test trajectories per dataset, which are the source trajectories of the pose-transfer evaluation below.

\noindent\textbf{NVS Pose Transfer.}
For pose transfer, we render five target views from five context views of a target scene, conditioned on latent actions encoded from a source scene, following the pose-transfer protocol of XFactor~\cite{mitchel2026xfactor}.
Source and target scenes are distinct scenes from the same dataset's test split.
We sample five source views at evenly spaced positions within a randomly selected temporal window and encode their latent actions relative to another frame in the same window.
The five target context views comprise the two endpoints of a target window and three randomly sampled interior frames, with the context view closest to the window center serving as the reference.
Source and target windows span at most 200, 20, 20, and 40 frames for RE10K, DL3DV, MVImgNet, and CO3Dv2, respectively.
All models are evaluated on the same 4,000 source--target pairs per dataset, and we average the dataset scores equally across the four datasets.

\noindent\textbf{NVS Generation Quality.}
We measure image quality using FID~\cite{heusel2017gans} with 2048-dimensional Inception-V3~\cite{szegedy2016rethinking} features.
For each dataset, the generated set contains the five synthesized views from each of the 4,000 pairs, and the real set contains the five target-scene context views from each pair.
We therefore compute FID from 20,000 generated and 20,000 real images per dataset, then average the four dataset-level scores.

\noindent\textbf{NVS Context Sweep.}
For \cref{fig:context,fig:context-datasets}, we use a fixed set of 512 pose-transfer pairs per dataset whose target scenes have at least 31 frames, so that every context count uses the same pairs.
With $N$ context views, we use the first $N$ frames of an ordering of the entire target scene that starts from the pair's target reference view and repeatedly adds the frame farthest in time from those already selected.

\noindent\textbf{Camera Motion Transfer in Video.}
For each source--target pair, the first 13 frames of the target video provide the context views, and latent actions extracted from the source video specify the camera motion.
As in minWM~\cite{zhao2026minwm}, the model generates one AR block of 16 frames at a time, attending to the context views and previously generated frames through a KV cache.
We generate 64 or 192 frames and score each non-overlapping 64-frame window separately.
A 64-frame video forms one window, and a 192-frame video forms three windows covering frames 1--64, 65--128, and 129--192.
Within each window, we sample every fourth generated frame and estimate their poses with VGGT-1B, without the context views.
We compute the metrics over all pairs of these frames and average them over videos.
All models use the same pairs and noise seeds.

\noindent\textbf{192-Frame Generation.}
For 192-frame generation, we evaluate 900 pairs with DL3DV sources, comprising 450 RE10K targets and 450 DL3DV targets.
The models are trained with a 64-frame horizon from 13 context views.
During 192-frame rollouts, the model attends to the 13 context views and only the most recent generated frames, so its attention never spans more than the 77 frames seen in training.
Older generated frames are evicted from the KV cache, while the context views are kept throughout.
In preliminary experiments, keeping all generated frames made generated videos break down, and evicting the initial context views made generation collapse.
\Cref{tab:video,tab:camera} report the mean over the three windows, and \cref{fig:long-windows} reports each window separately.

\noindent\textbf{64-Frame Generation.}
To evaluate camera motion transfer within the 64-frame training horizon (in-distribution), we run an evaluation separate from the 192-frame one, on a different set of 900 source--target pairs.
The pairs come from the test splits of RE10K, DL3DV, and CO3Dv2.
\Cref{tab:video64,tab:video64-dmd200} in \cref{sec:supp-video} report the results for the main video models, and \cref{tab:structure} and the left part of \cref{tab:local-vs-accumulated} use the same pairs.

\noindent\textbf{Video Quality.}
We measure video quality using FVD~\cite{unterthiner2018fvd}, computed with the I3D network~\cite{carreira2017quo} as implemented in StyleGAN-V~\cite{skorokhodov2022styleganv}.
The real clip for each pair consists of the 64 frames of the target video that follow its 13 context views.
We compute one FVD over all 900 generated clips and their real clips.
For 192-frame generation, we compute FVD separately for each 64-frame window against the same real clips, and \cref{tab:video} reports the mean of the three window scores.
FVD compares the feature distributions of generated and real clips, so it reflects the visual quality and temporal coherence of the generated videos but not whether each video follows its source camera motion.
We therefore interpret FVD together with pose accuracy.

\noindent\textbf{Composition Accuracy.}
We measure Composition Hit@1 in \cref{tab:ablation} on 1,000 view triples $(A,B,C)$, 250 per dataset, taken from the source videos of the NVS pose-transfer test pairs with frame gaps within the range seen in training.
Each pair has ten frames sampled from a single window.
$A$ is the reference view among them, and $B$ and $C$ are two of the other frames.
We compose the actions encoded with reference $A$ into an action from $B$ to $C$, $c=U_{AB}^\top U_{AC}$ for matrix actions and $c=z_{AC}-z_{AB}$ for vector actions.
The candidates are the actions encoded directly from $B$ to each of the other nine frames, $d_X=U_{BX}$ or $d_X=z_{BX}$, and the correct candidate is $X=C$.
For matrix actions, we use the squared geodesic distance $\|\log(c^\top d_X)\|_F^2$, where $\log$ is the principal matrix logarithm applied to each $\SO(16)$ block.
For vector actions, we use the squared Euclidean distance $\|c-d_X\|_2^2$.
Hit@1 is the fraction of triples for which $C$ is the nearest of the nine candidates, so chance level is $1/9$.

\noindent\textbf{Local vs. Global Actions.}
\Cref{tab:local-vs-accumulated} reports two evaluations, both with AUC at $30^\circ$.
The left part uses 64-frame generation and groups the frame pairs of each video by how far apart the two frames are: 4--20, 24--40, and 44--60 frames.
We compute AUC for each group within each video and average it over videos.
The right part reports the three windows of 192-frame generation.

\noindent\textbf{Composition Order.}
For \cref{fig:order}, each source video contains a turn of 5, 10, 15, or 20 degrees and a forward move, each over eight frames.
We render 16 source videos per turn angle with Mitsuba~3~\cite{Mitsuba3} in various synthetic scenes, each in both orders of the turn and the forward move.
We encode the turn and the forward move separately from the source frames, compose the two matrices in each order, and give the composed action to all frames of a single 16-frame AR block.
The context views are the first 13 frames of one of 32 target videos, 16 from RE10K and 16 from DL3DV, giving 512 pairs per turn angle.
Both orders of a pair use the same context views and the same generation noise.
VGGT-1B estimates the poses of the last context view and the 16 generated frames, and we take the displacement direction of the camera center from the last context view to the end of the block.
We compare the angle between the two orders' displacement directions with the corresponding source GT angle, which equals the turn angle.

\noindent\textbf{Cross-View Attention Correspondence.}
For \cref{fig:attention}, we use 300 test sequences of CO3Dv2.
In each sequence, we use five context views, with the first as the reference view, and a later frame as the target view.
All latent actions, including the target's, are encoded from the actual frames relative to the reference view.
GT correspondences come from projecting the CO3Dv2 point clouds into the target and reference views, keeping only patches that are consistent in both directions.
A target patch is counted as correct if the reference patch with the highest attention weight lies within one patch of the GT correspondence in both row and column.
In (c), the patch displacement is the larger of the row and column offsets between a target patch and its GT correspondence.
For the controls in (c), we replace the target's matrix in its attention to the reference view with the identity matrix or with the matrix at the same frame position in another sequence.
For 13 and 31 context views in (d), we add 8 or 26 views evenly spaced between the reference and target views, keeping the other views fixed.

\noindent\textbf{Camera Paths.}
The camera paths in \cref{fig:qual_side_by_side} and their errors are estimated with VGGT-$\Omega$~\cite{wang2026vggtomega}.
We empirically found that VGGT-$\Omega$ estimates poses more reliably than VGGT-1B on generated videos that break down, which happens often for the baselines, and therefore use it for the paths.
The source path consists of the GT poses of the source video at the same frames.
We scale each estimated path by one nonnegative factor fitted to the GT translations by least squares, without rotation alignment, and divide all paths by the largest distance of the source path from its first camera.
The position error is the mean distance between estimated and GT camera centers, and the rotation error is the mean angle between estimated and GT camera rotations.

\section{NVS Training Details}
\label{sec:appendix-compose}

We follow the XFactor framework~\cite{mitchel2026xfactor} to train the latent action encoder and the NVS decoder without camera labels.
XFactor, \ours, and its SO(2) variant use reconstruction-only training.
XFactor+Compose, LTA+Compose, and Projected Matrix add an auxiliary composition objective.
We describe the common recipe first and then the additional construction for each variant.

\noindent\textbf{Model Configuration.}
All models use $256\times256$ images and $16\times16$ patches.
The latent action encoder and the decoder each have eight transformer layers with an embedding dimension of 1,024 and 16 attention heads of 64 channels.
The encoder produces a 256-dimensional latent action for each reference--view pair.
Each decoder block has an attention within each view, an attention across views, and an MLP.
In XFactor, latent actions enter the decoder inputs: each context patch is concatenated with its view's latent action, and the target tokens are projected from the target's latent action.
In \ours, the target tokens are a learnable query, and latent actions are mapped to matrix actions that enter the attention across views (\cref{eq:attention}).
The matrix mapping of \ours has four $\SO(16)$ blocks, each with a dictionary of 256 skew-symmetric matrices, initialized with standard deviation 0.01 before skew-symmetrization.
The block size only has to divide the 64 channels of an attention head and be at least 4, so that each block is non-commutative and contains $\SO(4)$, as required by \cref{sec:supp-theory}.
Any of $n=4$, 8, 16, 32, and 64 meets these conditions, and we simply set $n=16$.
The encoder, matrix mapping, and decoder are trained jointly from scratch.

\noindent\textbf{Image Splitting.}
Following XFactor, we split the patches of each image into two complementary halves for 15 of every 16 samples, using a top--bottom, left--right, or diagonal-quadrant split.
The encoder computes the latent action from one half, and the decoder reconstructs the other half with it.
The remaining samples use full images.
This discourages the latent action from carrying the target's appearance, encouraging actions that transfer across scenes.

\noindent\textbf{Frame Sampling.}
Each sample is drawn from a temporal window of one video.
The window length is sampled up to a maximum that grows linearly during the first 50,000 steps of each stage.
The maximum grows from 40 to 100 frames for RE10K, 5 to 10 for DL3DV and MVImgNet, and 9 to 20 for CO3Dv2 in the single-view stage, and from 40 to 200, 6 to 20, 6 to 20, and 9 to 40 frames in the multi-view stage.
Within the window, we take the two endpoints and random interior frames, and the frame closest to the window center serves as the reference.
In the multi-view stage, longer windows are sampled more often, and the reference is kept near the window center.
The frame order is reversed with probability 0.5.
With probability 0.05 in the single-view stage and 0.02 in the multi-view stage, the target views are replaced by context views for self-reconstruction.

\noindent\textbf{Training Schedule and Data.}
We first train each model from scratch with one context view for 100,000 steps.
We then initialize its multi-view stage from the final single-view weights and train with five context views for another 200,000 steps.
Both stages use RE10K, DL3DV, MVImgNet, and CO3Dv2.
Dataset sampling is uniform in the single-view stage.
In the multi-view stage, the sampling weights are $3:5:2:2$ for RE10K, DL3DV, MVImgNet, and CO3Dv2, respectively.

\noindent\textbf{Optimization.}
We use AdamW with a learning rate of $4\times10^{-4}$, $\beta=(0.9, 0.95)$, and weight decay 0.005.
In each stage, the learning rate warms up linearly for 4,000 steps and then follows a cosine decay to a quarter of its peak.
We clip the gradient norm to 1.0.

\noindent\textbf{Reconstruction-Only Training.}
In the single-view stage, each sample contains a reference view $A$ and two target views $B$ and $C$.
The decoder independently reconstructs $B$ and $C$ from the context image $I_A$, using their latent actions relative to $A$.
Each sample therefore produces two direct predictions.
In the multi-view stage, each sample contains five context views and one target view.
The context view closest to the window center serves as the shared reference for encoding the remaining context views and the target.
The decoder reconstructs the target from all five context images, producing one direct prediction per sample.
XFactor, \ours, and the SO(2) variant use a global batch size of 128 in both stages.

\noindent\textbf{Reconstruction Loss.}
Each predicted image is supervised with
\begin{equation}
  \ell(\widehat I,I)
  =
  \operatorname{L1}(\widehat I,I)
  + 0.5\,\operatorname{LPIPS}(\widehat I,I),
\end{equation}
where L1 is the mean absolute pixel error and LPIPS uses VGG features~\cite{zhang2018lpips}.
The same loss is used for the direct and auxiliary predictions described below.

\noindent\textbf{Composed Latent Actions.}
Let $z_{AB}$ denote the latent action from reference view $A$ to view $B$.
For latent actions encoded relative to the same reference $A$, we construct the latent action from $B$ to another view $X$ as
\begin{equation}
  \widetilde z_{BX}=z_{AX}-z_{AB},
  \qquad
  \widetilde U_{BX}=U_{AB}^{\top}U_{AX},
  \label{eq:compose-vector-rebase}
\end{equation}
so that $\widetilde z_{BB}=0$ and $\widetilde U_{BB}=I$.
XFactor+Compose uses the vector form, and LTA+Compose and Projected Matrix use the matrix form.
The auxiliary objective trains the decoder to reconstruct images using these rebased latent actions.
We supervise the composed actions only through reconstruction.
A loss that directly matches composed and directly encoded latent actions admits trivial solutions in which all vector actions are zero or all matrix actions are the identity, and in preliminary experiments, we observed that such a loss kept the matrix actions close to the identity and lowered pose accuracy.
AC-LAM~\cite{wei2026aclam} similarly reports that a direct regularization of latent actions admits a trivial solution that collapses all latents to zero and is less stable than decoding from summed latents, and RotVLA~\cite{li2026rotvla} also supervises composed rotations through reconstruction.

\noindent\textbf{Matched Prediction Budget.}
We match the training budgets of reconstruction-only and composition training by counting target image predictions.
Reconstruction-only training makes two predictions per sample in the single-view stage and one in the multi-view stage, while composition training makes three in both stages: two direct and one composed.
The batch sizes in \cref{tab:compose-budget} are chosen according to these prediction counts, using fewer samples per step for composition training to keep the total number of predictions comparable.
Both recipes train for 100k single-view steps and 200k multi-view steps, yielding 51.2M predictions for reconstruction-only training and 52.8M for composition training, a difference of 3.1\%.
Both direct and composed predictions contribute gradients to the encoder and decoder, and the two recipes share the same architecture, optimizer, and scheduler.

\noindent\textbf{Single-View Composition Training.}
The direct predictions reconstruct $B$ and $C$ from $I_A$, as in reconstruction-only training.
The auxiliary prediction reconstructs $C$ from $I_B$, using $\widetilde z_{BC}$ or $\widetilde U_{BC}$ for the target.
Each sample therefore produces two direct predictions and one composed prediction.

\noindent\textbf{Multi-View Composition Training.}
We use a reference view $A$, four support views $S_1,\ldots,S_4$, and two target views $B$ and $C$.
The two direct predictions independently reconstruct $B$ and $C$ from $\{I_A,I_{S_1},\ldots,I_{S_4}\}$, with all latent actions encoded relative to $A$.
For the auxiliary prediction, we replace $I_A$ with $I_B$ and reconstruct $C$ from $\{I_B,I_{S_1},\ldots,I_{S_4}\}$.
We rebase every support and the target with \cref{eq:compose-vector-rebase}:
\begin{equation}
\begin{aligned}
  \widetilde z_{BS_k}&=z_{AS_k}-z_{AB}, &\qquad \widetilde z_{BC}&=z_{AC}-z_{AB},\\
  \widetilde U_{BS_k}&=U_{AB}^{\top}U_{AS_k}, &\qquad \widetilde U_{BC}&=U_{AB}^{\top}U_{AC}.
\end{aligned}
\end{equation}
All visible context views and the target therefore share reference $B$.
This construction reuses the latent actions encoded relative to $A$, without encoding additional image pairs relative to $B$.
As in the single-view stage, each sample produces two direct predictions and one composed prediction.
The direct and composed reconstruction losses are summed with equal weight to jointly update the encoder and decoder.

\noindent\textbf{Projected Matrix.}
Projected Matrix uses the same $\SO(16)$ matrix actions as \ours but applies them outside attention.
For each block $l$, four learned 16-dimensional vectors $Q^{(l)}\in\mathbb{R}^{16\times4}$ are transformed by $U^{(l)}$, and the resulting 256 values replace the latent action vector in XFactor's decoder input.
$Q^{(l)}$ is initialized with orthonormal columns and shared by the context and target views.
Projected Matrix is trained with the matrix composition objective above.

\begin{table}[t]
  \centering
  \caption{
    \textbf{Prediction Budgets.} Target-image predictions in reconstruction-only training (Recon) and composition training (Compose).
    Batch sizes are global, and Pred.\ counts predictions per sample; $2{+}1$ denotes two direct and one composed prediction, each counted as one.
    M denotes one million, and $\Delta$ is the relative difference from Recon.
  }
  \label{tab:compose-budget}
  \resizebox{\linewidth}{!}{%
  \begin{tabular}{lrrcrrcrr}
    \toprule
    & & \multicolumn{3}{c}{Recon} & \multicolumn{3}{c}{Compose} & \\
    \cmidrule(lr){3-5}\cmidrule(lr){6-8}
    Stage & Steps & Batch & Pred. & Total & Batch & Pred. & Total & $\Delta$ \\
    \midrule
    Single & 100k & 128 & 2 & 25.6M & 80 & $2{+}1$ & 24.0M & $-6.3\%$ \\
    Multi  & 200k & 128 & 1 & 25.6M & 48 & $2{+}1$ & 28.8M & $+12.5\%$ \\
    \midrule
    \textbf{Total} & \textbf{300k} & & & \textbf{51.2M} & & & \textbf{52.8M} & $\mathbf{+3.1\%}$ \\
    \bottomrule
  \end{tabular}}
\end{table}
\section{Video World Model Training Details}
\label{sec:supp-video-training}

\begin{table}[t]
  \caption{\textbf{192-Frame Camera Motion Transfer per Window.} RRA, RTA and AUC at $10^\circ$, $20^\circ$ and $30^\circ$ and FVD for 192-frame generation from 13 context views after 200 DMD steps, in three 64-frame windows. Camera poses and metrics are evaluated separately within each window. \ours achieves the highest RTA and AUC in every window, and the highest RRA and the lowest FVD in the last two windows, which are beyond the training horizon.}
  \label{tab:long}
  \centering
  \footnotesize
  \setlength{\tabcolsep}{2pt}
  \adjustbox{max width=\linewidth}{%
    \begin{tabular}{lrrrrrrrrrr}
\toprule
Model & \multicolumn{3}{c}{RRA $\uparrow$} & \multicolumn{3}{c}{RTA $\uparrow$} & \multicolumn{3}{c}{AUC $\uparrow$} & FVD $\downarrow$ \\
\cmidrule(lr){2-4}\cmidrule(lr){5-7}\cmidrule(lr){8-10}
 & $10^\circ$ & $20^\circ$ & $30^\circ$ & $10^\circ$ & $20^\circ$ & $30^\circ$ & $10^\circ$ & $20^\circ$ & $30^\circ$ & \\
\midrule
\multicolumn{11}{l}{\textit{Frames 1--64}} \\
XFactor~\citep{mitchel2026xfactor} & 61.55 & \textbf{82.72} & \textbf{90.39} & 50.00 & 79.27 & 88.77 & 14.77 & 36.36 & 50.58 & 417.14 \\
XFactor+Compose & \textbf{62.16} & 82.44 & 89.78 & 50.79 & 79.27 & 88.45 & 15.42 & 36.98 & 50.99 & 420.38 \\
AdaWorld~\citep{gao2025adaworld} & 21.86 & 42.19 & 55.96 & 5.93 & 17.69 & 29.91 & 0.58 & 2.99 & 6.72 & 435.17 \\
Olaf-World~\citep{jiang2026olaf} & 31.99 & 55.52 & 70.09 & 14.89 & 40.09 & 59.20 & 1.93 & 8.67 & 17.41 & \textbf{403.91} \\
\ours & 60.91 & 81.19 & 89.34 & \textbf{52.03} & \textbf{81.45} & \textbf{90.18} & \textbf{16.03} & \textbf{37.68} & \textbf{51.67} & 420.88 \\
\addlinespace
\multicolumn{11}{l}{\textit{Frames 65--128}} \\
XFactor~\citep{mitchel2026xfactor} & 52.27 & 72.92 & 81.50 & 36.15 & 62.45 & 73.61 & 9.79 & 26.43 & 38.31 & 768.91 \\
XFactor+Compose & 56.48 & 75.68 & 83.00 & 37.31 & 63.32 & 74.15 & 11.09 & 28.45 & 40.41 & 770.62 \\
AdaWorld~\citep{gao2025adaworld} & 23.97 & 45.19 & 58.91 & 5.24 & 15.97 & 28.24 & 0.48 & 2.71 & 6.27 & 1519.14 \\
Olaf-World~\citep{jiang2026olaf} & 22.72 & 44.42 & 58.59 & 8.36 & 23.29 & 37.55 & 0.76 & 4.06 & 9.05 & 1518.57 \\
\ours & \textbf{58.71} & \textbf{77.91} & \textbf{85.82} & \textbf{40.87} & \textbf{70.23} & \textbf{81.31} & \textbf{12.44} & \textbf{31.52} & \textbf{44.58} & \textbf{720.57} \\
\addlinespace
\multicolumn{11}{l}{\textit{Frames 129--192}} \\
XFactor~\citep{mitchel2026xfactor} & 36.92 & 58.31 & 69.40 & 21.29 & 42.96 & 56.82 & 4.55 & 14.17 & 22.94 & 1282.61 \\
XFactor+Compose & 43.37 & 63.13 & 72.70 & 25.84 & 48.65 & 61.33 & 6.51 & 18.55 & 28.01 & 1171.89 \\
AdaWorld~\citep{gao2025adaworld} & 24.49 & 45.59 & 59.89 & 9.53 & 23.64 & 37.35 & 0.85 & 4.00 & 8.67 & 3106.70 \\
Olaf-World~\citep{jiang2026olaf} & 22.61 & 44.33 & 58.98 & 6.99 & 19.24 & 32.07 & 0.55 & 3.05 & 7.05 & 3598.04 \\
\ours & \textbf{54.87} & \textbf{74.71} & \textbf{83.14} & \textbf{39.69} & \textbf{67.55} & \textbf{79.30} & \textbf{11.69} & \textbf{29.41} & \textbf{41.96} & \textbf{957.71} \\
\bottomrule
\end{tabular}%
  }
\end{table}

All video world models, including the baselines, use the same data and training recipe up to the stage at which they are compared, and differ only in their action conditioning.
Every model takes its actions or cameras from a pretrained encoder that stays frozen during video training.
We describe the common recipe first and then the action conditioning of each model.

\noindent\textbf{Model Configuration.}
All video world models start from Wan2.1-T2V-1.3B~\cite{wan2025} and follow the minWM training recipe~\cite{zhao2026minwm}, with the text input fixed to the text encoder's embedding of an empty prompt, zero-padded to Wan's text length.
In AR training and generation, each AR block contains four latent frames (16 RGB frames), and attention spans at most 20 latent frames, covering the 13 context views and 64 generated frames.

\noindent\textbf{Frame Sampling.}
Each training clip consists of consecutive frames at $256\times256$ resolution, and its start is sampled uniformly for every sample.
Training clips have 65 frames in the single-image stage and 77 frames in the later stages.
The first frame in the single-image stage and the first 13 frames in the later stages serve as context, and the remaining 64 frames are the targets.
The actions and cameras of every model are expressed relative to the last context frame.

\noindent\textbf{Training Schedule.}
SFT first uses one context image for 10,000 steps and then 13 context views for 2,000 steps.
We use the single-image stage to establish motion transfer before introducing multi-view context.
In a preliminary run trained with 13 context views from the start, the generated videos mostly continued the target video's own camera motion instead of following the source motion.
\Cref{fig:multiview} compares the final model with a model trained with one context image in every stage.
AR training then runs for 8,000 steps, followed by CD for 2,000 steps and DMD for 200 steps.
CD distills from a frozen copy of the 8,000-step AR model, and the final generator uses four denoising steps per AR block.
In DMD, the real and fake score models are initialized from the 13-view SFT model.

\noindent\textbf{Optimization.}
The video model is trained with AdamW, a learning rate of $2\times10^{-6}$, $\beta=(0, 0.999)$, weight decay 0.01, and a global batch size of 32 in every stage.
In DMD, the fake score model is updated at every step with a learning rate of $4\times10^{-7}$, and the generator every fifth step.

\noindent\textbf{Action Conditioning in \ours.}
The latent action encoder and matrix mapping come from the NVS model after 200k multi-view steps.
Latent actions enter through the PRoPE~\cite{li2025prope} branch of minWM, a parallel attention branch in each self-attention block whose output projection is initialized to zero.
We replace the camera matrices of this branch with the matrix actions of \cref{eq:attention}.
We encode one latent action for each video latent, with a local reference that starts at the last context frame and moves every 8 frames, and compose the matrices along this chain.
The SO(2) model in \cref{tab:structure} uses the SO(2) NVS encoder (\cref{sec:appendix-compose}).

\noindent\textbf{Vector Baselines.}
XFactor and XFactor+Compose use their NVS encoders from the same stage, and AdaWorld~\cite{gao2025adaworld} and Olaf-World~\cite{jiang2026olaf} use their released latent action models.
Olaf-World's encoder is trained on $480\times272$ (width$\times$height) frames, so we crop each original video frame at its center to this aspect ratio and resize it to $480\times272$.
As in \ours, all vector baselines accumulate local actions from the last context frame, here by addition, so that each video latent is conditioned on its motion relative to that frame.
XFactor and XFactor+Compose follow the same chain as \ours.
AdaWorld encodes frame pairs within the frame spacing used in its training, and Olaf-World reads the whole clip at once and groups its actions in fours, one group per video latent, as in its own action transfer.
All vector baselines condition the video model with FiLM after self-attention, $(1+\gamma)\odot h+\beta$, where $\gamma$ and $\beta$ come from a linear layer with SiLU in each block, followed by zero-initialized projections.
The width of this layer is chosen so that each baseline adds about the same number of parameters per block as the \ours branch.
FiLM after self-attention gave the best accuracy among the vector-conditioning schemes we tested with the XFactor and XFactor+Compose encoders (\cref{sec:supp-injection}).
XFactor-Local in \cref{tab:local-vs-accumulated} conditions each frame only on the latent action from its preceding anchor frame, without accumulation.

\noindent\textbf{Projected Matrix.}
Projected Matrix uses its NVS encoder and vectors $Q^{(l)}$ from the same stage.
Its matrices are composed along the same chain as in \ours and then transform $Q^{(l)}$ as in its NVS decoder.
The resulting 256 values condition the video model with the same FiLM layers as the vector baselines.

\noindent\textbf{SE(3) Camera Baselines.}
Because our setting assumes that the training videos come without camera labels, the camera baselines in \cref{tab:camera} do not use the dataset poses either.
Instead, we estimate camera poses and intrinsics for every training clip with VGGT-$\Omega$~\cite{wang2026vggtomega}, using the released VGGT-Omega-1B-416-Reproduction checkpoint, or with the released E-RayZer~\cite{zhao2026erayzer} checkpoint.
Poses are expressed relative to the last context frame, and translations are divided by the 20th-percentile depth of that frame from the same forward pass.
A clip whose largest camera displacement exceeds the 99.9th percentile of this value over the training clips is scaled down to it.
The cameras enter the same branch with its original PRoPE encoding.
At evaluation, the cameras of the context views come from the target video and those of the generated frames from the source video, each expressed relative to its own last context frame and scaled by that frame's depth.
The intrinsics are the median over the target context views.

\section{Additional Experimental Results}
\label{sec:supp-results}
\label{sec:supp-video}

\begin{table*}[t]
  \centering
  \footnotesize
  \setlength{\tabcolsep}{2pt}
  \begin{minipage}[t]{0.485\linewidth}
    \centering
    \caption{\textbf{64-Frame Camera Motion Transfer after 4,000 AR Steps.} RRA, RTA and AUC at $10^\circ$, $20^\circ$ and $30^\circ$ for 64-frame generation from 13 context views on 900 source--target pairs, before distillation. \ours achieves the highest RTA and AUC at every threshold.}
    \label{tab:video64}
    \adjustbox{max width=\linewidth}{\begin{tabular}{lrrrrrrrrr}
\toprule
Model & \multicolumn{3}{c}{RRA $\uparrow$} & \multicolumn{3}{c}{RTA $\uparrow$} & \multicolumn{3}{c}{AUC $\uparrow$} \\
\cmidrule(lr){2-4}\cmidrule(lr){5-7}\cmidrule(lr){8-10}
 & $10^\circ$ & $20^\circ$ & $30^\circ$
 & $10^\circ$ & $20^\circ$ & $30^\circ$
 & $10^\circ$ & $20^\circ$ & $30^\circ$ \\
\midrule
XFactor~\citep{mitchel2026xfactor} & 65.90 & 82.29 & 89.68 & 34.50 & 65.09 & 78.38 & 11.16 & 28.57 & 41.68 \\
XFactor+Compose & 66.77 & 82.76 & \textbf{89.73} & 30.95 & 61.15 & 75.75 & 9.64 & 26.14 & 39.12 \\
AdaWorld (global)~\citep{gao2025adaworld} & 35.27 & 53.46 & 65.01 & 5.56 & 16.80 & 29.34 & 0.82 & 3.76 & 7.90 \\
AdaWorld (local) & 37.50 & 55.01 & 65.88 & 6.05 & 17.95 & 30.85 & 1.03 & 4.32 & 8.86 \\
Olaf-World (global)~\citep{jiang2026olaf} & 39.87 & 59.21 & 71.16 & 9.12 & 25.05 & 41.10 & 1.70 & 6.72 & 13.03 \\
Olaf-World (local) & 44.64 & 63.23 & 73.94 & 9.75 & 27.04 & 42.97 & 1.93 & 7.49 & 14.28 \\
\ours (Ours) & \textbf{68.44} & \textbf{83.38} & 89.38 & \textbf{39.52} & \textbf{67.44} & \textbf{78.51} & \textbf{14.05} & \textbf{32.66} & \textbf{45.23} \\
\bottomrule
\end{tabular}
}
  \end{minipage}\hfill
  \begin{minipage}[t]{0.5\linewidth}
    \centering
    \caption{\textbf{64-Frame Camera Motion Transfer after 200 DMD Steps.} RRA, RTA and AUC at $10^\circ$, $20^\circ$ and $30^\circ$ and FVD for 64-frame generation from 13 context views on the same pairs as \cref{tab:video64}, after distillation. \ours achieves the highest RTA and AUC at every threshold and the highest or near-highest RRA.}
    \label{tab:video64-dmd200}
    \adjustbox{max width=\linewidth}{\begin{tabular}{lrrrrrrrrrr}
\toprule
Model & \multicolumn{3}{c}{RRA $\uparrow$} & \multicolumn{3}{c}{RTA $\uparrow$} & \multicolumn{3}{c}{AUC $\uparrow$} & FVD $\downarrow$ \\
\cmidrule(lr){2-4}\cmidrule(lr){5-7}\cmidrule(lr){8-10}
 & $10^\circ$ & $20^\circ$ & $30^\circ$
 & $10^\circ$ & $20^\circ$ & $30^\circ$
 & $10^\circ$ & $20^\circ$ & $30^\circ$ & \\
\midrule
XFactor~\citep{mitchel2026xfactor} & 69.18 & 85.81 & \textbf{92.82} & 40.52 & 72.32 & 84.57 & 13.50 & 33.00 & 46.95 & 170.52 \\
XFactor+Compose & 69.68 & \textbf{86.11} & 92.64 & 38.56 & 69.62 & 82.22 & 12.43 & 31.46 & 45.22 & 172.29 \\
AdaWorld~\citep{gao2025adaworld} & 34.07 & 53.14 & 65.05 & 5.26 & 17.21 & 30.78 & 0.80 & 3.83 & 8.39 & 166.49 \\
Olaf-World~\citep{jiang2026olaf} & 39.38 & 59.47 & 71.54 & 8.85 & 26.19 & 43.40 & 1.54 & 6.39 & 13.06 & \textbf{162.19} \\
\ours (Ours) & \textbf{70.06} & 85.75 & 92.28 & \textbf{47.03} & \textbf{76.28} & \textbf{86.88} & \textbf{17.05} & \textbf{37.44} & \textbf{50.82} & 175.25 \\
\bottomrule
\end{tabular}
}
  \end{minipage}
\end{table*}

\subsection{NVS Results per Dataset}
\label{sec:appendix}

\Cref{tab:nvs-probe-datasets,tab:nvs-tps-datasets} give the pose
probe and transfer results of the main paper for each of the four
datasets, and \cref{fig:context-datasets} gives the context-view
sweep for each dataset.

\subsection{Composition During NVS Training}
\label{sec:supp-training-metrics}

\begin{figure}[t]
  \centering
  \includegraphics[width=\linewidth]{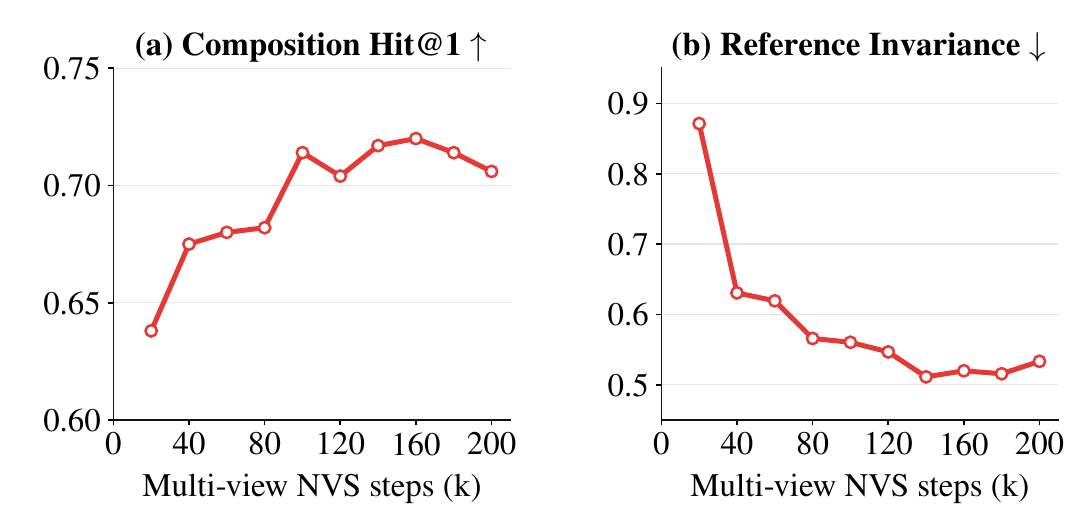}
  \caption{\textbf{Composition During NVS Training.} Composition Hit@1 (a) and reference invariance (b) of \ours over the multi-view NVS training stage, evaluated every 20k steps. Reference invariance is the median Frobenius distance between the relative actions of the same view pair encoded with two different reference views.}
  \label{fig:training-metrics}
\end{figure}

\Cref{fig:training-metrics} tracks two measures of compositional structure in \ours over the multi-view NVS stage, which has no explicit composition loss.
For views $i$ and $j$ and a reference view $r$, let $U_{ri}^\top U_{rj}$ be the relative action from $i$ to $j$ composed from the actions encoded with reference $r$.
Composition Hit@1 (\cref{sec:supp-eval}, with $(r,i,j)=(A,B,C)$) compares it with the action $U_{ij}$ encoded directly from $i$ to $j$.
It counts a hit when $U_{ij}$ is the closest to $U_{ri}^\top U_{rj}$ among the actions $U_{ik}$ from $i$ to the other views $k$, so it checks this relation by retrieval instead of reporting a distance.
Reference invariance compares it with the relative action under another reference $r'$, $\|U_{ri}^\top U_{rj}-U_{r'i}^\top U_{r'j}\|_F$, and we report the median over view pairs.

\subsection{192-Frame Generation}
\label{sec:supp-long}

\Cref{tab:long} gives the per-window numbers behind the 192-frame results of the main paper at $10^\circ$, $20^\circ$, and $30^\circ$.
\Cref{tab:video} reports their mean over the three 64-frame windows, and \cref{fig:long-windows} plots RRA, RTA, and AUC at $30^\circ$ and FVD for each window.

\subsection{64-Frame Generation}

\noindent\textbf{Evaluation Setting.}
The main video comparison in \cref{tab:video,tab:camera} uses 192-frame generation.
It needs long source motion, so all of its sources come from DL3DV, and two of its three windows lie beyond the 64-frame training horizon.
To also measure camera control within the training horizon and with sources from every dataset, we evaluate 64-frame generation on a separate set of 900 source--target pairs drawn from RE10K, DL3DV, and CO3Dv2.
\Cref{tab:structure} and the left part of \cref{tab:local-vs-accumulated} use the same pairs.

\noindent\textbf{Results after 4,000 AR Steps.}
\Cref{tab:video64} reports the results after 4,000 AR steps, before distillation.
\ours achieves the highest RTA and AUC at every threshold and the highest RRA at $10^\circ$ and $20^\circ$.
In RRA at $30^\circ$, \ours, XFactor, and XFactor+Compose are nearly tied.
AdaWorld and Olaf-World show substantially worse camera control accuracy.
The table also includes AdaWorld and Olaf-World trained with local actions, as in their original world models, where each video latent is conditioned only on its own latent action without accumulation.
Both remain far below \ours and only slightly above their global versions.

\noindent\textbf{Results after 200 DMD Steps.}
\Cref{tab:video64-dmd200} reports the same evaluation after 200 DMD steps for the main video models.
\ours again achieves the highest RTA and AUC at every threshold, and the order of the models in RTA and AUC is the same as after 4,000 AR steps at every threshold, and in RRA, \ours, XFactor, and XFactor+Compose remain nearly tied.

\subsection{Vector Conditioning Schemes}
\label{sec:supp-injection}

We also compare vector conditioning schemes using the frozen encoders of XFactor and XFactor+Compose (\cref{tab:injection}).
The schemes addressed here are: add the latent action vectors after patch embedding, add them to $Q$, $K$, and $V$ in the parallel branch, apply FiLM to the output of the parallel branch, or apply FiLM after self-attention.
In \ours, the parallel branch takes the $Q$, $K$, and $V$ of self-attention, applies the matrix actions as in \cref{eq:attention}, and adds its result through a zero-initialized output projection.
The two parallel-branch schemes use the same branch and replace only the matrix actions.
One adds the action vector of each frame to $Q$, $K$, and $V$ after projecting it with the same weights.
The other keeps $Q$, $K$, and $V$ unchanged and applies FiLM computed from the action vector to the attention output of the branch before its output projection.

At 4,000 AR training steps, FiLM after self-attention performs best among these schemes, but its AUC remains below that of \ours with either encoder.
The two parallel branch schemes perform far below \ours and also below FiLM after self-attention, although they use the same branch as \ours.
The branch alone therefore does not explain the performance of \ours.
This comparison also motivates the FiLM placement used for the vector baselines in \cref{sec:setup}.

\begin{table*}[t]
  \caption{\textbf{Vector-Conditioning Schemes.} RRA, RTA and AUC at $10^\circ$, $20^\circ$ and $30^\circ$ for 64-frame camera motion transfer from 13 context views after 4,000 AR steps, on the same pairs as \cref{tab:video64}. FiLM after self-attention performs best among the vector-conditioning schemes, and \ours achieves the highest RTA and AUC and the highest or near-highest RRA.}
  \label{tab:injection}
  \centering
  \small
  \setlength{\tabcolsep}{6pt}
  \begin{tabular}{lrrrrrrrrr}
\toprule
Variant & \multicolumn{3}{c}{RRA $\uparrow$} & \multicolumn{3}{c}{RTA $\uparrow$} & \multicolumn{3}{c}{AUC $\uparrow$} \\
\cmidrule(lr){2-4}\cmidrule(lr){5-7}\cmidrule(lr){8-10}
  & $10^\circ$ & $20^\circ$ & $30^\circ$ & $10^\circ$ & $20^\circ$ & $30^\circ$ & $10^\circ$ & $20^\circ$ & $30^\circ$ \\
\midrule
\multicolumn{10}{l}{\textit{XFactor encoder}} \\
Add after patch embedding & 29.77 & 48.34 & 60.79 & 5.95 & 16.79 & 28.67 & 1.09 & 4.05 & 8.04 \\
Add to $Q$, $K$, $V$ (parallel) & 31.49 & 50.65 & 63.62 & 5.38 & 16.75 & 29.26 & 0.92 & 3.80 & 7.97 \\
FiLM on parallel output (parallel) & 27.21 & 45.02 & 57.69 & 4.74 & 14.52 & 25.89 & 0.67 & 2.98 & 6.44 \\
FiLM after self-attention & 65.90 & 82.29 & 89.68 & 34.50 & 65.09 & 78.38 & 11.16 & 28.57 & 41.68 \\
\midrule
\multicolumn{10}{l}{\textit{XFactor+Compose encoder}} \\
Add after patch embedding & 32.57 & 51.82 & 64.71 & 6.30 & 18.13 & 31.03 & 1.13 & 4.35 & 8.88 \\
Add to $Q$, $K$, $V$ (parallel) & 42.98 & 63.40 & 75.02 & 7.69 & 23.55 & 39.11 & 1.43 & 5.97 & 12.14 \\
FiLM on parallel output (parallel) & 30.94 & 49.47 & 61.97 & 5.63 & 15.87 & 27.98 & 1.03 & 3.79 & 7.65 \\
FiLM after self-attention & 66.77 & 82.76 & \textbf{89.73} & 30.95 & 61.15 & 75.75 & 9.64 & 26.14 & 39.12 \\
\midrule
\multicolumn{10}{l}{\textit{\ours\ (Ours)}} \\
Transform $Q$, $K$, $V$, and output (parallel) & \textbf{68.44} & \textbf{83.38} & 89.38 & \textbf{39.52} & \textbf{67.44} & \textbf{78.51} & \textbf{14.05} & \textbf{32.66} & \textbf{45.23} \\
\bottomrule
\end{tabular}

\end{table*}

\section{Additional Qualitative Results}
\label{sec:supp-demos}

\subsection{Multi-View Context}
\label{sec:supp-multiview}

\begin{figure*}[t]
  \centering
  \includegraphics[width=\textwidth]{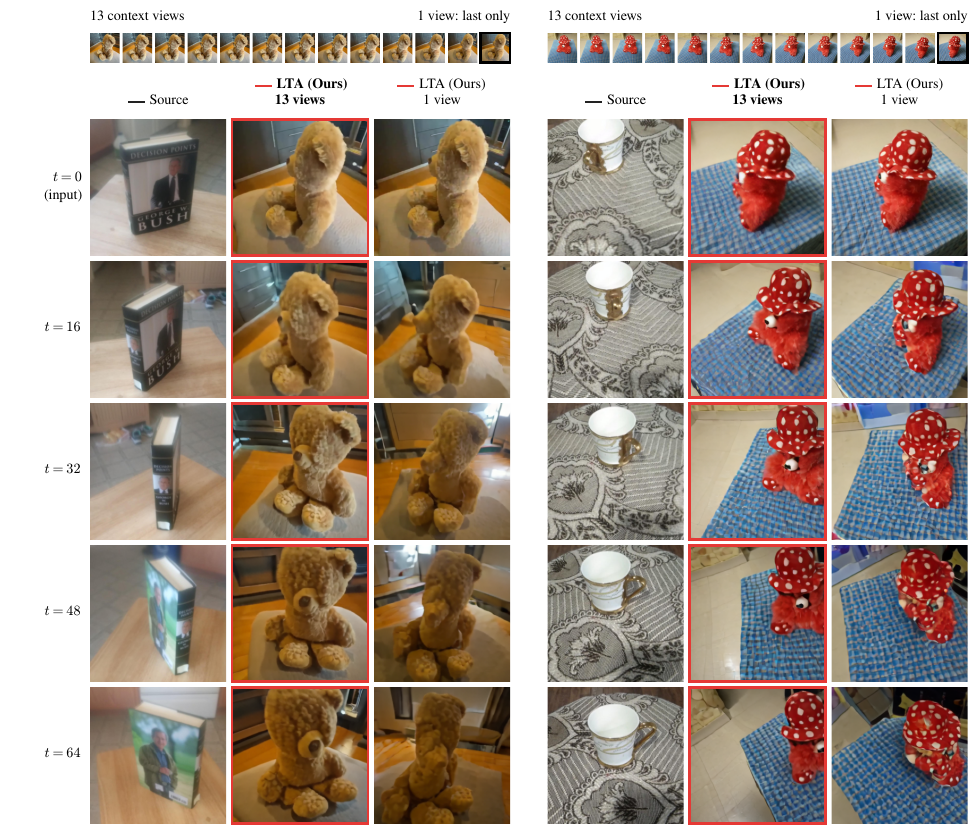}
  \caption{\textbf{Multi-View versus Single-View Context.} Generation by \ours from the 13 context views shown on top and by \ours trained with single-view image as context, the last of those views, following the same source video. When the camera turns toward the face that only the earlier views show, the 13-view model keeps it consistent with those views.}
  \label{fig:multiview}
\end{figure*}

Multiple context views can show parts of the scene that the last context view does not.
\Cref{fig:multiview} compares the final \ours model, trained with 13 context views, with \ours trained with one context image in every stage (\cref{sec:supp-video-training}).
The one-image model receives only the last of the 13 views, and both models use the same source motion.
In both examples, the earlier context views show the face of the doll, and the last view shows it from the side or back.
When the camera turns toward the face, the model with 13 views draws a face consistent with the earlier views.
The one-image model has to generate the face from scratch, and the generated face becomes blurry or loses its shape.

\subsection{More Camera Motion Transfer Examples}
\label{sec:supp-transfer-examples}

\begin{figure*}[t]
  \centering
  \includegraphics[width=\textwidth]{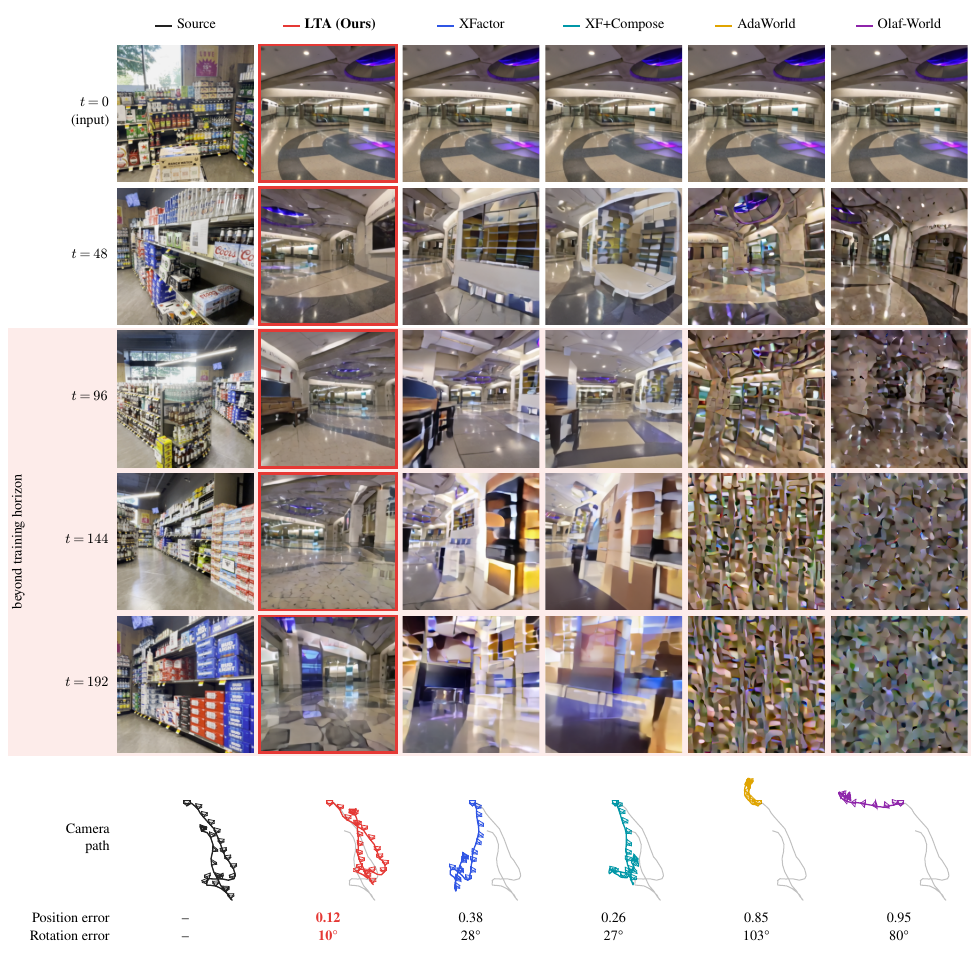}
  \caption{\textbf{192-Frame Camera Motion Transfer.} Same setting and layout as \cref{fig:qual_side_by_side}b; shaded rows are beyond the training horizon.}
  \label{fig:supp-long-a}
\end{figure*}

\begin{figure*}[t]
  \centering
  \includegraphics[width=\textwidth]{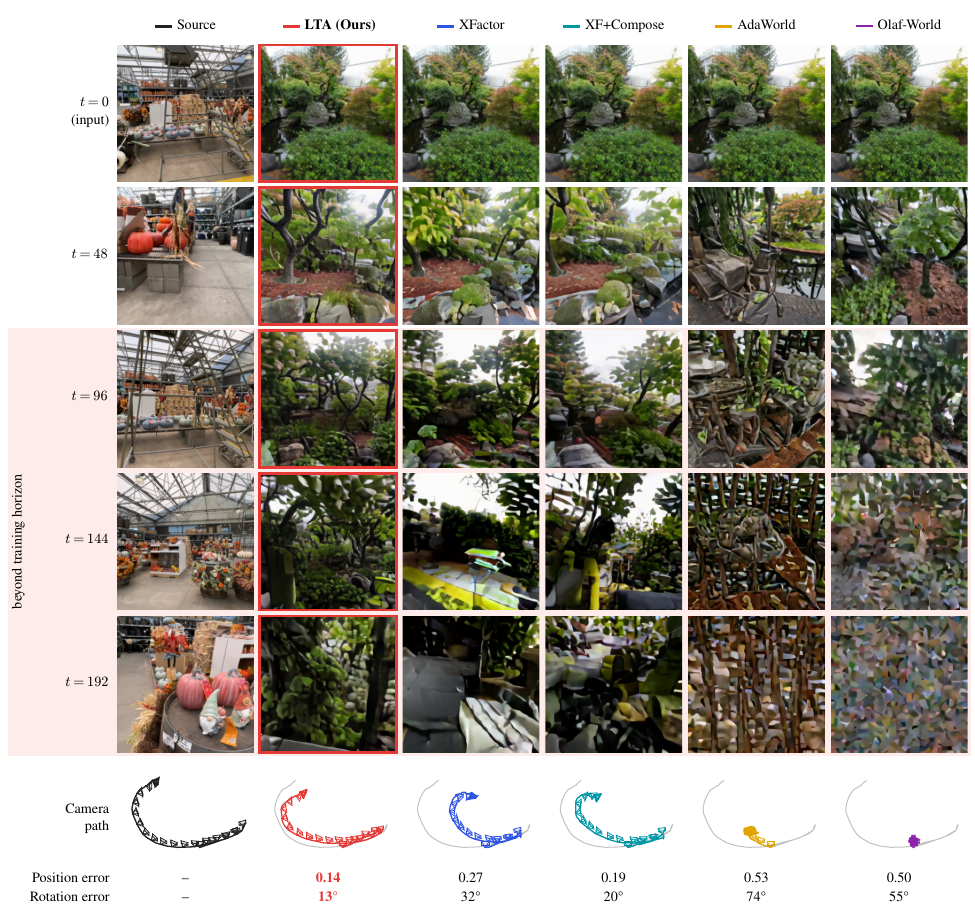}
  \caption{\textbf{192-Frame Camera Motion Transfer.} Same setting and layout as \cref{fig:qual_side_by_side}b; shaded rows are beyond the training horizon.}
  \label{fig:supp-long-b}
\end{figure*}

\begin{figure*}[t]
  \centering
  \includegraphics[width=\textwidth]{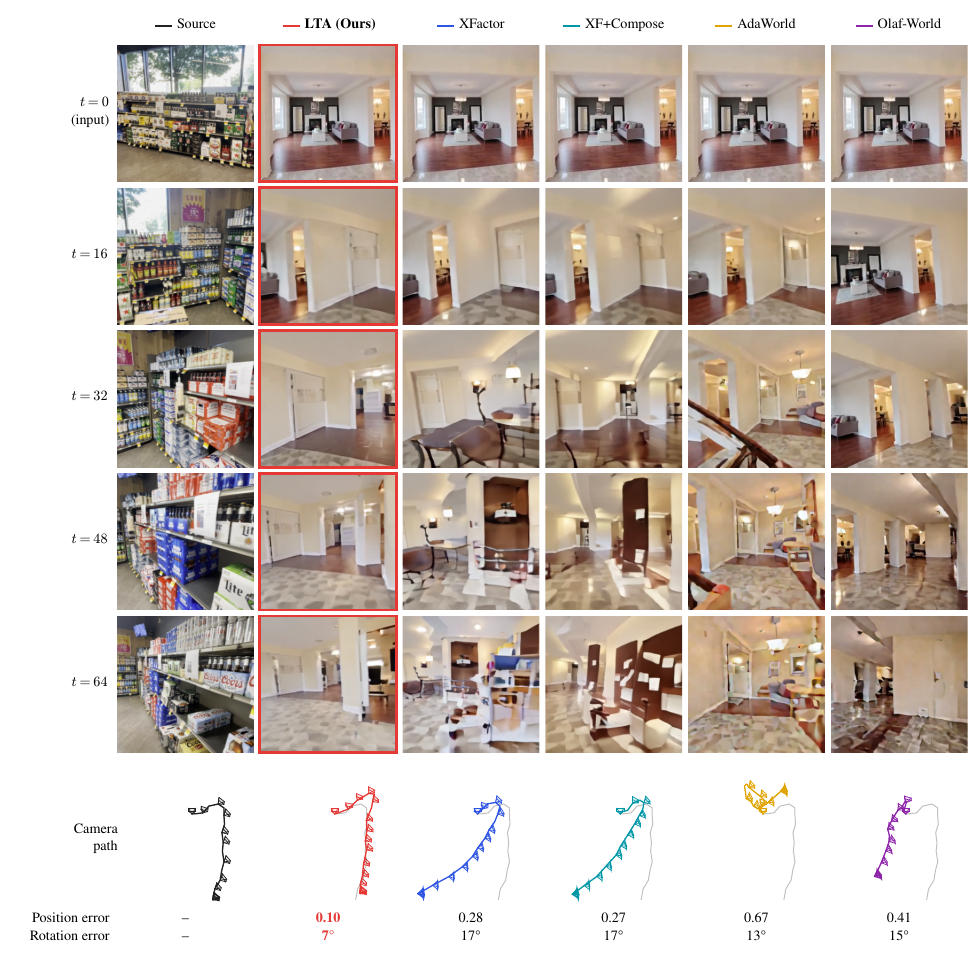}
  \caption{\textbf{64-Frame Camera Motion Transfer.} Same setting and layout as \cref{fig:qual_side_by_side}a.}
  \label{fig:supp-transfer-a}
\end{figure*}

\begin{figure*}[t]
  \centering
  \includegraphics[width=\textwidth]{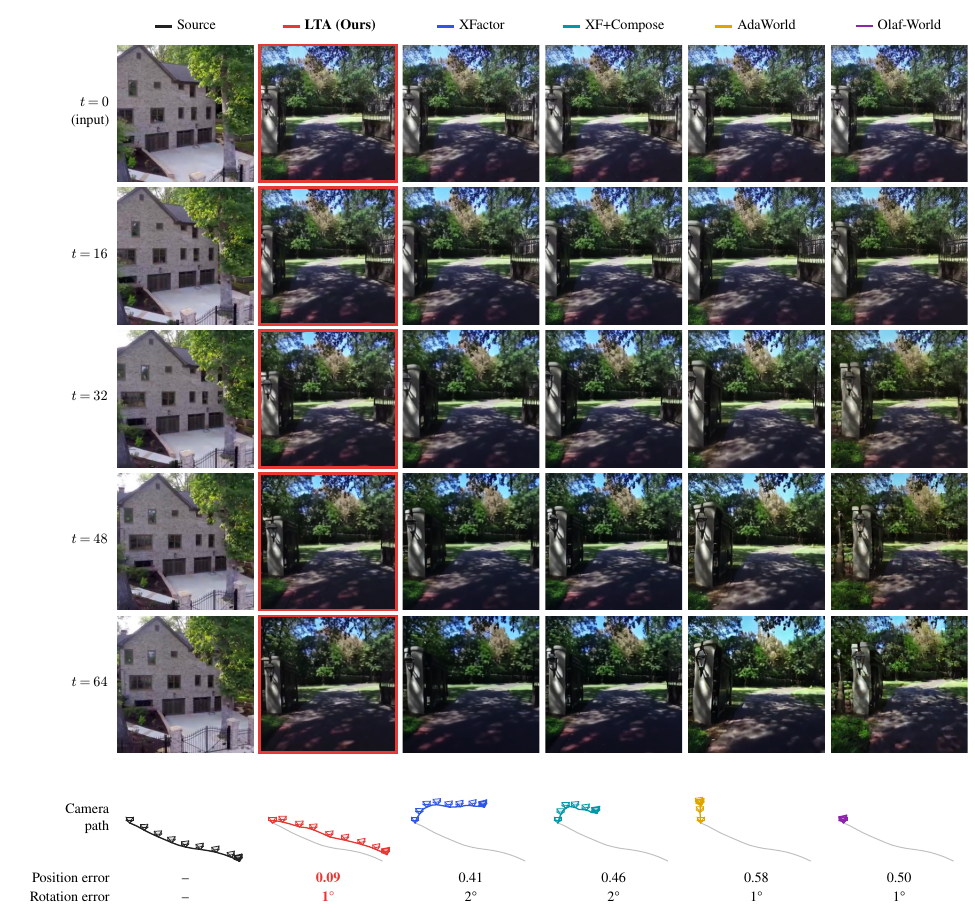}
  \caption{\textbf{64-Frame Camera Motion Transfer.} Same setting and layout as \cref{fig:qual_side_by_side}a.}
  \label{fig:supp-transfer-b}
\end{figure*}

\Cref{fig:supp-long-a,fig:supp-long-b} show more 192-frame examples, and \cref{fig:supp-transfer-a,fig:supp-transfer-b} show more 64-frame examples, in the same setting as \cref{fig:qual_side_by_side}.
The camera paths and their errors are computed as described in \cref{sec:supp-eval}.

\subsection{Keyboard Control of Video World Models}

\begin{figure*}[t]
  \centering
  \includegraphics[width=\textwidth]{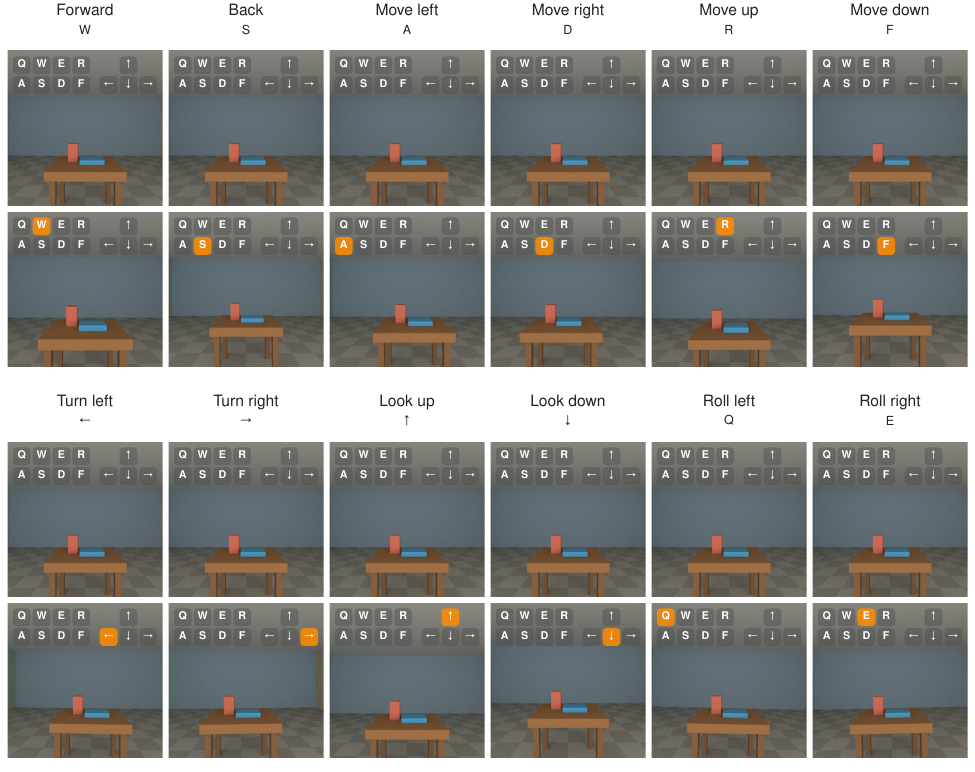}
    \caption{\textbf{Key Primitives.} Each key is the latent action between the two frames shown, taken from a clip rendered in a simple simulated room with Mitsuba~3~\cite{Mitsuba3}.}
  \label{fig:keyboard-sim}
\end{figure*}

Next, we show some additional demonstrations of \ours used as an interactive world model, in which a user can steer the video generation from a keyboard instead of a source video.
Previous latent action based world models~\cite{gao2025adaworld,jiang2026olaf,garrido2026learning} obtain such controls from labeled actions of the target environment, by finetuning the model or by training a mapping from known actions to latent actions.
Here, we show another way that requires no labeled data or further training.
We render a short clip of each primitive camera motion in a simple simulated room with Mitsuba~3~\cite{Mitsuba3}, encode the latent action from each clip once with the frozen encoder of \ours, and bind each resulting action to a key (\cref{fig:keyboard-sim}).
The keys only name these latent actions for illustration, and the model receives the latent actions themselves.
W and S move the camera forward and back, A and D move it left and right, R and F move it up and down, $\leftarrow$ and $\rightarrow$ turn it left and right, $\uparrow$ and $\downarrow$ tilt it up and down, and Q and E roll it left and right (\Cref{fig:method_overview} labels the forward move with $\uparrow$ instead of W).

\begin{figure*}[t]
  \centering
  \includegraphics[width=\textwidth]{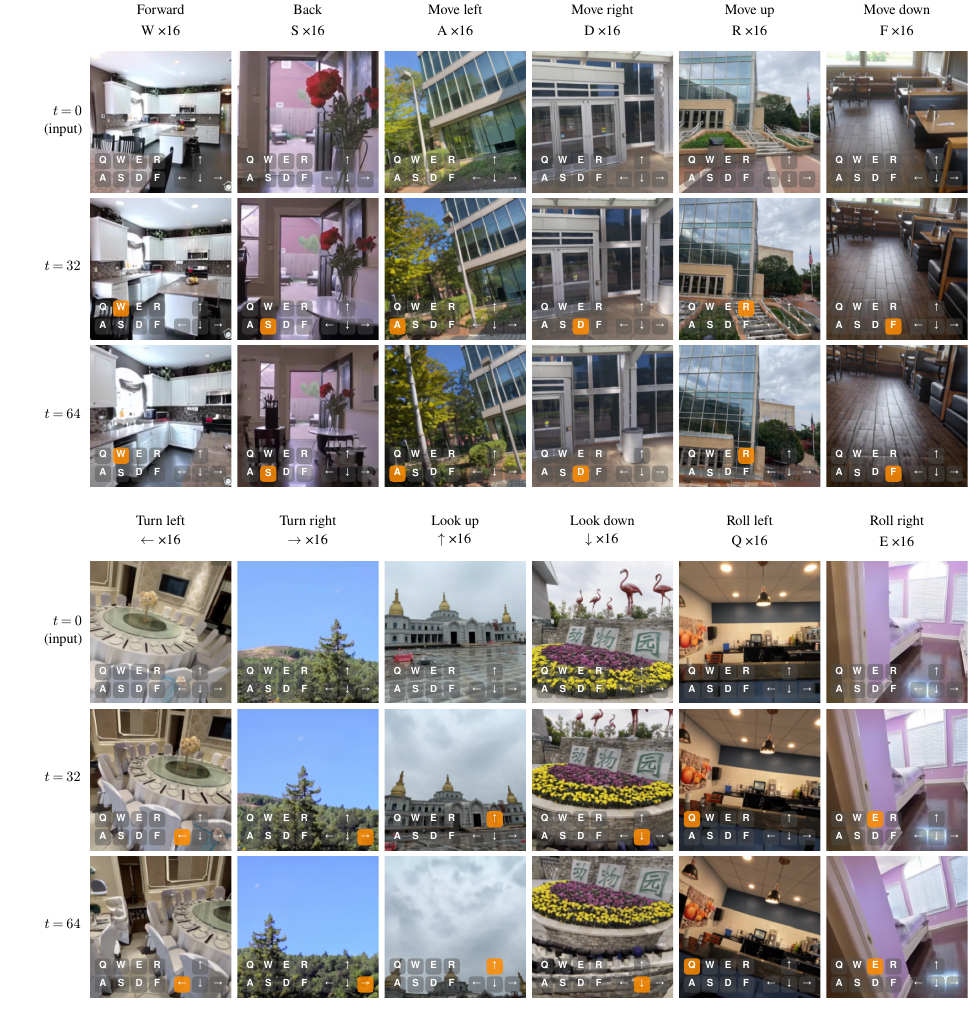}
  \caption{\textbf{Single Keys.} Each column presses one key 16 times (64 frames) in a different
  scene; top: moves, bottom: turns. The key held at each frame is highlighted in the keyboard overlay,
  and $t=0$ is the last of the 13 context views.}
  \label{fig:keyboard-keys}
\end{figure*}

\begin{figure*}[t]
  \centering
  \includegraphics[width=\textwidth]{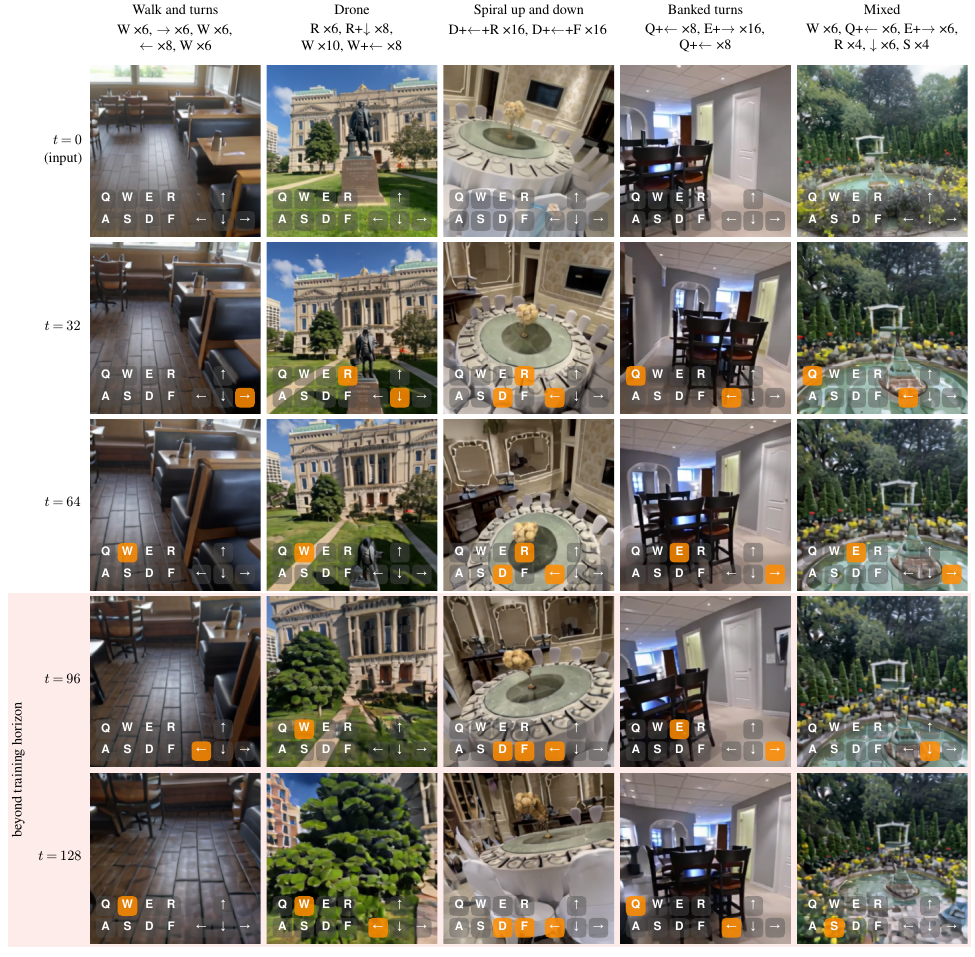}
  \caption{\textbf{Key Combinations.} Keys held together multiply their actions;
  each column is one key string in a different scene, and the keys held at each frame are
  highlighted in the keyboard overlay. Rows beyond the training horizon (64 frames) are shaded.}
  \label{fig:keyboard-combos}
\end{figure*}

Each press lasts one latent frame (four RGB frames) and multiplies its key's action onto the accumulated action, and keys held together multiply their actions within the same press.
We use the final \ours model and generate from the 13 context views of a real scene.
\Cref{fig:keyboard-keys} presses each key 16 times (64 frames) in a different scene, and the generated camera moves in the direction of each key.
\Cref{fig:keyboard-combos} combines keys over 128 frames, beyond the 64-frame training horizon.

\subsection{Handheld Phone Videos}

\begin{figure*}[t]
  \centering
  \includegraphics[width=\textwidth]{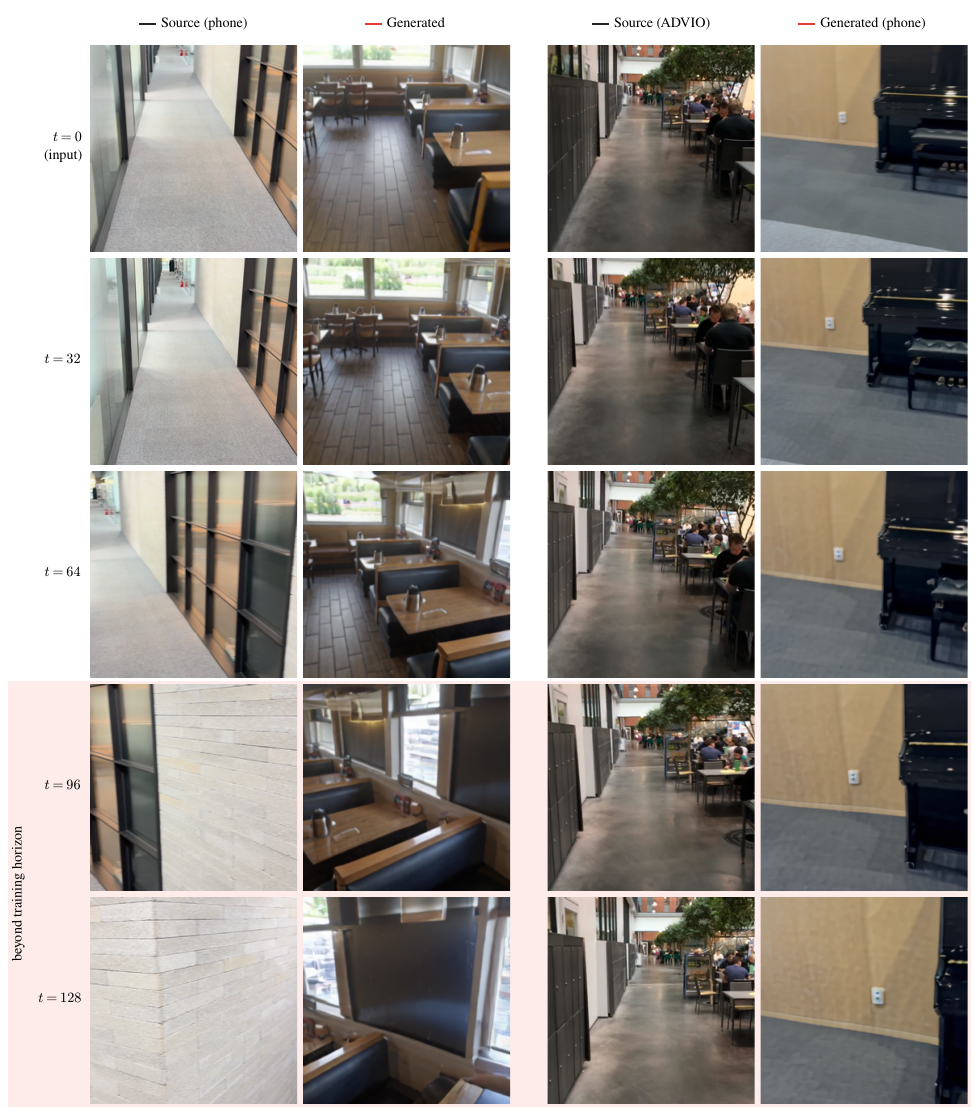}
  \caption{\textbf{Transfer of Handheld Phone Videos.} Left: a phone recording of our own is the source and a DL3DV scene the target.
  Right: a handheld walk from ADVIO~\cite{cortes2018advio} is the source and a room we recorded with a phone the target.
  Both targets use 13 context views. Rows beyond the training horizon (64 frames) are shaded.}
  \label{fig:handheld}
\end{figure*}

The sources and targets in the previous experiments all come from public datasets.
\Cref{fig:handheld} applies \ours to handheld videos that are used neither in training nor in evaluation.
On the left, a phone recording of an office corridor that we made ourselves is the source, and a cafe scene from DL3DV is the target.
On the right, a handheld walk from ADVIO~\cite{cortes2018advio} is the source, and the target is a room that the authors recorded with a phone, so the target scene also comes from outside the datasets.
Both examples use the final \ours model with 13 context views, and the figure shows the first 128 frames, beyond the 64-frame training horizon.
The generated videos follow the camera motion of the sources, and on the left the walk down the corridor and the turn toward the right wall carry over to the cafe scene.

\subsection{Moving Content in the Source and the Target}

\begin{figure*}[t]
  \centering
  \includegraphics[width=\textwidth]{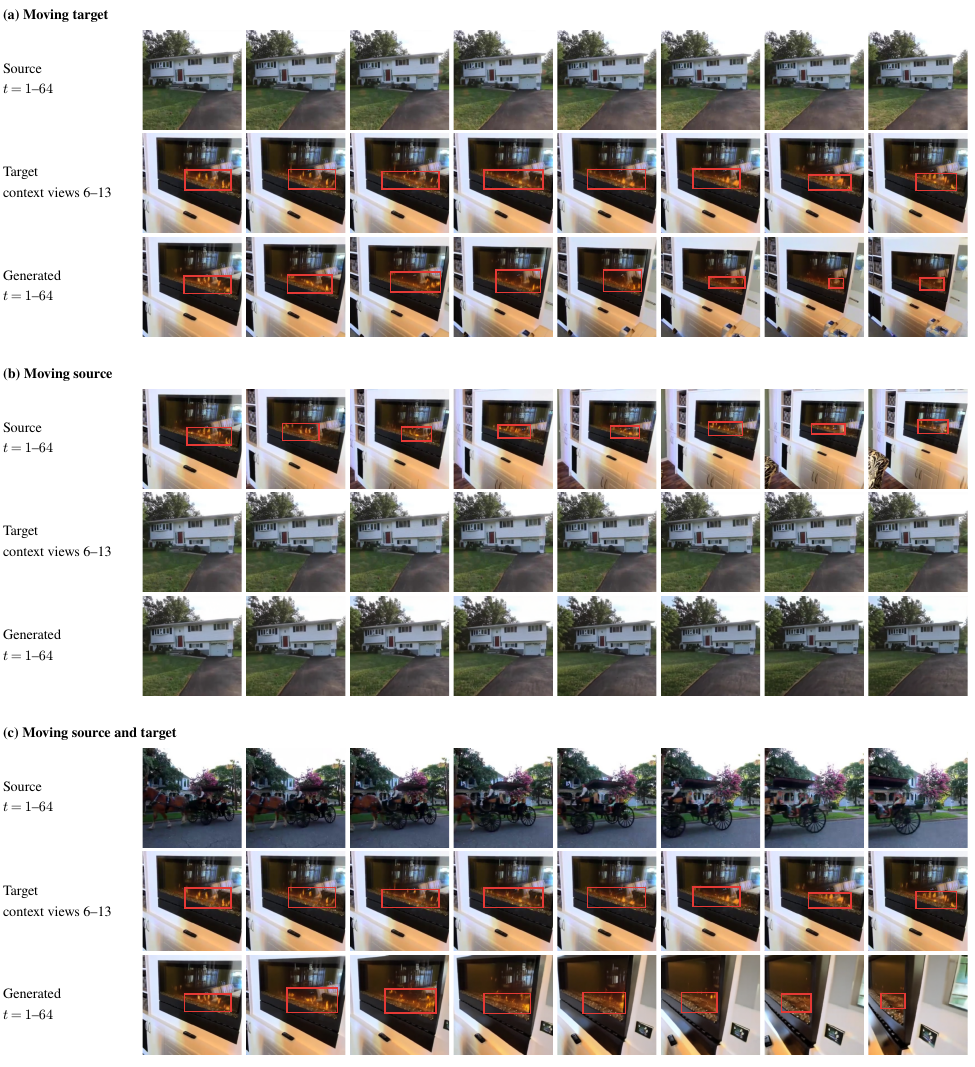}
  \caption{\textbf{Moving Content in the Source and the Target.} Each case shows source frames,
  the last eight of the 13 context views of the target, and the generated frames; source and generated
  frames are spread over the 64 generated frames ($t=1, 10, \ldots, 64$). Red boxes mark the flames.
  (a) Fireplace flames that move in the target context views keep moving in the generated frames.
  (b) The same pair with the roles swapped: the generated video follows the camera of the fireplace
  video but shows no flames.
  (c) With a moving carriage in the source and the fireplace scene as the target, the flames keep moving and the carriage does not appear.}
  \label{fig:dynamic-context}
\end{figure*}

\Cref{fig:dynamic-context} shows what carries over when the source or the target contains moving content.
In (a), the target is a scene with moving fireplace flames, and the flames keep moving in the generated video while the camera follows the source.
In (b), the same pair is used with the roles swapped.
The generated video follows only the camera motion of the fireplace video, and the flickering of the flames does not carry over.
In (c), the source shows a moving carriage and the target is the fireplace scene.
The flames keep moving, and the carriage does not appear.
We attribute the moving flames to the video prior of the pretrained Wan2.1 model, and the absence of moving content from the source to actions that are learned through novel view synthesis and describe changes of viewpoint.

\end{document}